\documentclass[11pt,letterpaper]{article}

\usepackage[T1]{fontenc}
\usepackage{times}
\usepackage[margin=1in]{geometry}
\usepackage[dvipsnames]{xcolor}
\usepackage{graphicx}
\usepackage{amsmath,amssymb}
\usepackage{booktabs}
\usepackage{array}
\usepackage{xltabular}
\usepackage{placeins}
\usepackage[numbers,sort&compress]{natbib}
\usepackage[format=plain,labelformat=simple,labelsep=period,font=small]{caption}
\usepackage[font=footnotesize,skip=3pt,subrefformat=parens]{subcaption}
\usepackage[hyphens]{url}
\usepackage[shortlabels,inline]{enumitem}
\definecolor{linkblue}{rgb}{0.21,0.49,0.74}
\usepackage[breaklinks,colorlinks,allcolors=linkblue]{hyperref}

\title{Agreement Is Not Enough: Model-Refined Segmentation Benchmarks Can Favor the Refiner's Family}
\author{Lian Duan\textsuperscript{1,2}\qquad Shuchen Dong\textsuperscript{1,3}\qquad Jingwei Duan\textsuperscript{1}\\[5pt]
{\small\textsuperscript{1}The University of Texas MD Anderson Cancer Center}\\
{\small\textsuperscript{2}Graduate School of Biomedical Sciences, The University of Texas Health Science Center at Houston}\\
{\small\textsuperscript{3}Department of Biostatistics and Data Science, The University of Texas Health Science Center at Houston}}

\date{}

\begin{document}
\maketitle
\begin{abstract}
Foundation models increasingly refine the labels of vision benchmarks.
Because the refined labels agree better with careful human annotation, changes in model rankings are interpreted as corrections.
We show that this inference can fail: a benchmark can move closer to careful annotation and still favor the family of the model that refined it.
COCO has been repaired twice, by annotators (Sama-COCO) and with SAM (COCO-ReM), and both repairs bring its masks closer to the independently drawn masks of LVIS.
Only the human repair also brings the model rankings closer.
The repair with SAM eliminates all 12 ranking reversals of the original labels relative to LVIS but introduces 13 others, all in favor of SAM's relatives.
With identical predictions, these models trail COCO-trained detectors by 2.8 AP on average under LVIS but lead by 1.7 AP under COCO-ReM.
Pixels that the refined masks leave out, mostly in holes, at occluders and along object outlines, account for 92\% of this shift.
When another model refines the same labels, its own relatives gain the most.
Networks without SAM weights acquire the advantage by training on SAM-refined masks, and less than half of their gain under COCO-ReM remains under LVIS.
A benchmark rewards models that share its annotation convention, and refining its labels with a model can transfer this advantage from one family to another rather than remove it.
Refined benchmarks should therefore name their tool, and comparisons that involve its relatives should be confirmed on independent labels.
\end{abstract}

\section{Introduction}
\label{sec:intro}

Researchers increasingly use foundation models to repair outdated benchmark labels. COCO-ReM refines the instance masks of COCO with SAM~\cite{singh2024-cocorem}, and other models are already trained on the resulting labels~\cite{chen2024-expanding}. Because the repaired labels agree better with careful human annotation~\cite{lin2025-samrefiner}, researchers trust them and interpret changes in model rankings as corrections. COCO-ReM's authors evaluated fifty detectors and found that those with sharper masks ranked higher after refinement. They concluded that these detectors ``were being incorrectly
penalized''~\cite{singh2024-cocorem}. This interpretation assumes that better labels give better rankings.

We can test this assumption on COCO because four sets of masks are available for its images: the original polygons~\cite{lin2014-coco}, a human revision called Sama-COCO~\cite{zimmermann2023-samacoco}, COCO-ReM,
and LVIS masks~\cite{gupta2019-lvis}, drawn from scratch by annotators before SAM was developed. Consider a practitioner choosing between ViTDet-B's own masks and masks predicted by SAM ViT-B from ViTDet-B's boxes. ViTDet-B's own masks score higher under all three sets of human annotations, by 5.6 AP under LVIS. On the same images, SAM ViT-B scores 0.8 AP higher under COCO-ReM. The predictions are identical across evaluations, and only the labels differ.

\begin{figure}[t]
\centering
\includegraphics[width=\linewidth]{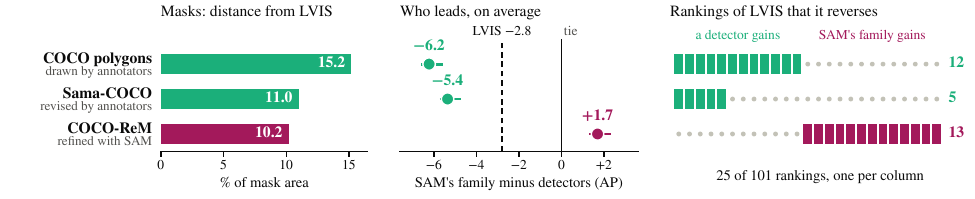}
\caption{\textbf{Both repairs improve mask agreement with LVIS, but only the human repair improves agreement in model rankings.} Left: share of the combined mask area on which each set of labels differs from LVIS. Middle: mean difference in mask AP between ten models related to SAM and eight detectors (80 pairs, SAM minus detector), with 95\% bootstrap intervals. The dashed line gives the difference under LVIS. Right: each column shows one of the 25 rankings reversed by at least one set of labels among the 101 significant under LVIS. No ranking is reversed by both COCO's polygons and COCO-ReM.}
\label{fig:first}
\end{figure}

Both repairs reduce the area on which COCO's masks differ from LVIS by about 30\% (Figure~\ref{fig:first}). The human repair also brings the rankings closer to those under LVIS. COCO's polygons reverse 12 of the 101 rankings that are significant under LVIS. Sama-COCO retains five of these reversals and introduces none. COCO-ReM, whose masks are closest to LVIS, eliminates all 12 reversals and introduces 13 others. All 12 original reversals favor detectors trained on COCO's polygons. All 13 new reversals favor models related to SAM, even though we exclude SAM ViT-H, the network that drew the masks.

One possibility is that SAM's relatives draw better masks and COCO-ReM is the first benchmark to reveal the difference. Participants in a human study rated SAM's masks above those of an LVIS-trained detector~\cite[\S{}7.4]{kirillov2023-segment}. They rated LVIS masks higher still, and COCO-trained detectors score higher on average under LVIS. Mask quality alone does not explain which models benefit from refinement. We applied the same procedure to the same polygons with SegNext~\cite{liu2024-segnext}, an interactive segmenter not built on SAM. Agreement with LVIS again improved, but SegNext's relatives gained the most.

Each tool follows its own annotation convention, that is, its own rule for which pixels belong to an object. For example, the LVIS mask includes the entire bowl, whereas COCO-ReM and SAM both exclude the food (Figure~\ref{fig:w7_crossed_closeup_key}). Pixels that LVIS includes and COCO-ReM leaves out account for 92\% of the shift toward SAM's family. Most lie in holes, at occluders or along object outlines. Agreement measures how many pixels differ between two sets of labels without distinguishing which model those differences favor. We can predict the direction from the model's origin. Before scoring eight further SAM-derived networks, we recorded the predicted direction of the shift under four sets of labels, and all eight networks showed the predicted shifts.

The advantage also extends to networks without SAM weights. We train two such architectures on COCO's polygons and on SAM-refined masks of the same objects. Training on the refined masks raises AP by 2.7 and 5.1 under COCO-ReM, but only by 0.2 (not significant) and 1.9 under LVIS. Restoring the left-out pixels to COCO-ReM reduces the gains to 0.4 and 1.4. The same pixels thus favor both SAM-derived models and networks whose only connection to SAM is their training masks. Such scores are already used to report progress: on COCO-ReM, a ViTDet-B trained on COCO-ReM outperforms a COCO-trained ViTDet-L three times its size~\cite[\S{}4.4]{singh2024-cocorem}.

\emph{A benchmark rewards models that share its annotation convention. Models acquire a convention through inherited weights or training labels.} Long before COCO-ReM, COCO's polygons already favored detectors trained on them. Refined labels remain useful because they agree more closely with careful annotation and models learn from them. Benchmarks should identify the tool that drew the masks. Comparisons involving its relatives or networks trained on its masks should also be checked on labels of another origin.

\section{Mask agreement and model rankings}
\label{sec:setup}
\label{sec:agreement}

We score fixed predictions against several sets of labels for the same images. Any change in a comparison therefore comes from the labels.

\paragraph{Labels.}
Three published sets of masks share COCO's categories. Annotators drew COCO's polygons~\cite{lin2014-coco}. For Sama-COCO~\cite{zimmermann2023-samacoco}, annotators revised the polygons under instructions to be ``extremely
precise''. For COCO-ReM~\cite{singh2024-cocorem}, SAM ViT-H refined the polygons, followed by human inspection. We compare all three sets of labels with LVIS~\cite{gupta2019-lvis}. Annotators drew the LVIS validation masks from scratch before SAM was developed. No model in this paper was trained on these masks. In a study by SAM's authors, participants rated LVIS masks highest, above masks from SAM, a detector and COCO~\cite[Fig.~11]{kirillov2023-segment}. LVIS has its own conventions, notably masks without holes. We therefore use it as an independent annotation, without assuming it is ground truth. When we say that labels \emph{favor} a model, the comparison is relative to LVIS unless another baseline is named. In this section we use the 4,134 image--category pairs across 3,211 images for which LVIS provides exhaustive annotations and COCO-ReM refined COCO's own masks (the \emph{COCO--LVIS subset}). LVIS's categories are mapped one to one to COCO's, and one evaluator computes mask AP on the subset for every set of labels (Appendix~\ref{app:domains}).

\paragraph{Models.}
Eight \emph{detectors}, all trained on COCO, predict their own masks: three versions of Mask R-CNN~\cite{he2017-maskrcnn}, ViTDet-B~\cite{li2022-vitdet}, Mask2Former R50 and Swin-L~\cite{cheng2022-mask2former}, YOLO11m and YOLO11x~\cite{jocher2024-yolo11}. The ten models in \emph{SAM's family} use boxes from Mask R-CNN or ViTDet-B as prompts, following SAM's authors~\cite[\S{}7.4]{kirillov2023-segment}. Each box source is paired with five networks related to SAM through weights, distillation or training data: SAM ViT-B, SAM 2.1 B+ and L, MobileSAM and FastSAM-x~\cite{kirillov2023-segment,ravi2024-sam2,zhang2023-mobilesam,zhao2023-fastsam}, the last only through SAM's masks. We exclude SAM ViT-H, which drew COCO-ReM's masks, so that no model is scored against its own output. This gives 80 pairs across the two groups and 28 pairs of
detectors. For each pair, the \emph{gap} is the difference in mask AP between the two models. The \emph{shift} under a set of labels is the mean over pairs of the gap under those labels minus the gap under LVIS. Intervals are 95\% bootstrap intervals over images.

\paragraph{The two repairs favor different families.}
Both repairs improve agreement with LVIS. COCO's polygons differ from LVIS on 15.2\% of the combined mask area, Sama-COCO on 11.0\% and COCO-ReM on 10.2\%. COCO-ReM also agrees more closely with LVIS object by object (mean intersection over union, IoU, 0.844 versus 0.805 for Sama-COCO). The AP gaps differ substantially (Figure~\ref{fig:first}, middle). SAM's family trails the detectors by 6.2 AP under COCO's polygons, 5.4 under Sama-COCO and 2.8 under LVIS. Under COCO-ReM it leads by 1.7 AP. Relative to the polygons, both repairs move the gap toward SAM's family. Sama-COCO does not reach the gap under LVIS, whereas COCO-ReM exceeds it by 4.5 AP. The gap differs by 7 AP between the repairs, more than Mask2Former gains under LVIS by replacing ResNet-50 with Swin-L (6.6 AP).

\paragraph{COCO-ReM replaces the old reversals with new ones.}
Under LVIS, 101 of the 108 pairs have a significant gap, defined by a 95\% interval that excludes zero. COCO's polygons reverse 12 of these rankings, that is, give the gap the opposite sign, all in favor of a detector. Sama-COCO retains five of the 12 reversals and introduces none. COCO-ReM eliminates all 12 but reverses 13 other rankings. All 13 reversals are significant and favor SAM's family, despite detector leads of 1.3 to 5.6 AP under LVIS. We find the same pattern for eight further SAM-derived networks introduced in Section~\ref{sec:crossing}. Of 119 rankings, the polygons reverse 25, Sama-COCO reverses 17 and COCO-ReM reverses 24. Again, the polygons and COCO-ReM reverse no rankings in common. Human revision improved agreement with LVIS in both masks and rankings, whereas refinement with SAM improved only mask agreement (Appendix~\ref{app:rankings}). The number of reversals depends on which models are compared. The shift does not hinge on any one of them: it stays between 4.1 and 5.3 AP when any one of SAM's networks or any one detector is left out (Appendix Table~\ref{tab:ex13_leave_one_out}).

\begin{figure}[t]
\centering
\begin{minipage}[c]{0.53\linewidth}
\includegraphics[width=\linewidth]{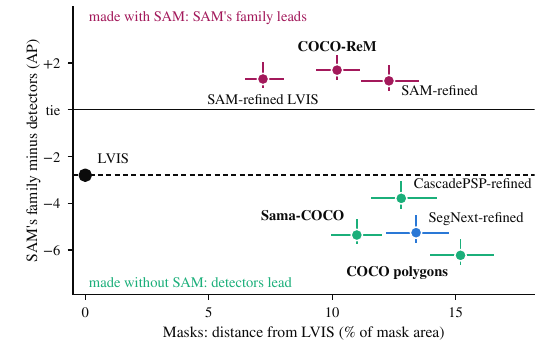}
\end{minipage}\hfill
\begin{minipage}[c]{0.44\linewidth}
\caption{\textbf{Which family leads depends on the tool, even at similar levels of agreement with LVIS.} Mask disagreement with LVIS and mean AP gap between SAM's family and the detectors for seven sets of labels and LVIS (80 pairs, COCO--LVIS subset). Magenta: made with SAM; blue: with SegNext; green: by annotators or with CascadePSP. Bold: the
three published sets of Figure~\ref{fig:first}. Bars: 95\% bootstrap intervals.}
\label{fig:plane}
\end{minipage}
\end{figure}

\paragraph{The shift persists at higher agreement.}
We created additional sets of labels to vary the refinement tool and agreement with LVIS separately (Figure~\ref{fig:plane}). Across levels of agreement, every set made with SAM shifts the comparison toward SAM's family by 4.0 to 4.5 AP. Applying SAM to LVIS's own objects gives the closest agreement with LVIS, with differences on only 7.2\% of the area, yet the shift is still 4.1 AP. Human inspection does not eliminate the shift either: it is 4.5 AP for the published, inspected masks and 4.0 AP for our run of COCO-ReM's refiner without inspection (the \emph{SAM-refined} labels).

\paragraph{The reversals are between families.}
When both detectors are trained on COCO's polygons, the effects of their shared convention largely cancel, and COCO-ReM reverses none of their 27 significant rankings. Among sixteen detectors with different designs and training labels, no reversal is significant under both COCO-ReM and LVIS (Appendix~\ref{app:swap-panel}). Under LVIS, Mask2Former Swin-L also leads Cascade ViTDet-L by 1.4 AP [0.6, 2.0], consistent with the ranking highlighted by COCO-ReM's authors~\cite{singh2024-cocorem}. Every ranking that COCO-ReM reverses in the main comparison involves a relative of SAM and a detector. The gap between two detectors can also change when one is trained on refined masks (Section~\ref{sec:yardstick}).

\paragraph{Can mask quality explain the reversals?}
Participants rated SAM's masks above an LVIS-trained detector's~\cite[\S{}7.4]{kirillov2023-segment}. Three observations nevertheless argue against treating labels drawn with SAM as neutral when evaluating its relatives. First, better labels need not put
SAM's family ahead. CascadePSP~\cite{cheng2020-cascadepsp} also improves agreement with LVIS (12.8\% of the area differs). None of the models uses weights or labels from CascadePSP. Under its labels the detectors retain their lead, and the number of reversals falls from 12 to 6. Second, sharpness alone does not explain who gains. Switching from LVIS to COCO-ReM gives Mask2Former and ViTDet-B, detectors known for fine masks, gains of 0.5 to 1.2 AP above the detector average. SAM's relatives gain 3.3 to 7.2 AP above that average, except for FastSAM, which shares only SAM's labels and gains 1.2 and 1.7 AP above average (Appendix Figure~\ref{fig:w6_lineage_dots_arrows}). Third, when SegNext refines the same polygons, the gain goes to SegNext's
relatives (Section~\ref{sec:crossing}). COCO-ReM rewards a particular annotation convention.

\section{What COCO-ReM leaves out}
\label{sec:mechanism}

\begin{figure}[t]
\centering
\includegraphics[width=\linewidth]{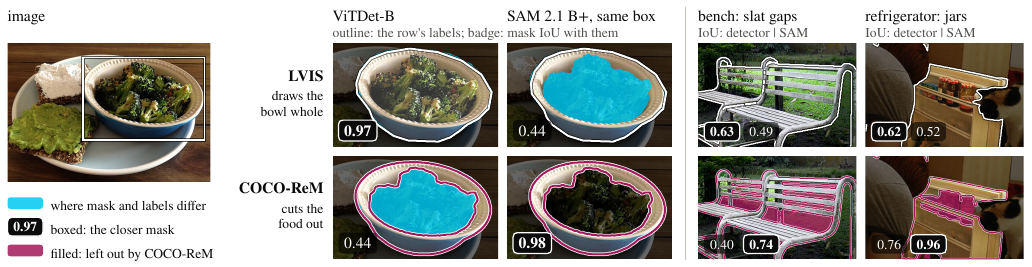}
\caption{\textbf{The higher-IoU mask depends on the labels.} Each row uses a different set of labels. Left: ViTDet-B and SAM 2.1 B+ segment the object in the same ViTDet-B box. Badges show each mask's IoU with the labels in that row. In the two right-hand images, the detector's IoU appears first.
The LVIS mask includes the entire bowl and favors the detector. The COCO-ReM mask excludes the food and favors SAM. Right: two more
images with the same reversal. We sampled 20 cases at random in which COCO-ReM leaves a hole. In each case we used the ViTDet-B detection that best matches LVIS. Switching from LVIS to COCO-ReM favors SAM over the detector in 6 cases where the detector previously led. No reversal favors the detector (all 20 in Figures~\ref{fig:strip_col_1} to~\ref{fig:strip_col_4}).}
\label{fig:w7_crossed_closeup_key}
\end{figure}

For objects that LVIS masks in full, COCO-ReM leaves holes, excludes occluders and draws a tighter outline. The food in a bowl, the gaps in a bench and the jars in a refrigerator door are all left out
(Figure~\ref{fig:w7_crossed_closeup_key}). SAM's relatives, prompted with a detector's box, tend to segment objects the same way. How much of the shift do these differences account for?

\paragraph{Restoring the left-out pixels.}
\label{sec:mechanism-writes}
We edit the labels while holding predictions fixed. For each matched pair of COCO-ReM and LVIS objects, we identify the pixels that LVIS includes and COCO-ReM leaves out. Restoring these pixels to COCO-ReM reduces the shift from 4.5 to 0.3 AP. Removing just these pixels from LVIS produces a shift of 4.1 AP. We estimate each group's share by averaging the effects of the two edits. On this measure, the left-out pixels account for 92\% of the shift (Table~\ref{tab:cutouts-main}; Appendix~\ref{app:cutouts}, which says what we fixed beforehand). Pixels added by COCO-ReM make up almost a third of the pixels on which matched masks differ but account for almost none of the shift. Among the left-out pixels, holes and occluders are the most visible and account for 38\% of the shift. Other left-out pixels within 10 px of the outline account for another 43\%.

\begin{table}[t]
\centering
\small
\begin{tabular}{@{}lcc@{}}
\toprule
Pixels on which COCO-ReM and LVIS differ & Share of pixels (\%) & Share of the shift (\%) \\
\midrule
Left out: holes and occluders & 22 & 38 [32, 42] \\
Left out: within 10 px of the outline & 30 & 43 [40, 48] \\
Left out: farther from the outline & 17 & 11 [8, 13] \\
Added & 31 & 5 [$-$1, 11] \\
\midrule
Everything left out & 69 & 92 [86, 99] \\
\bottomrule
\end{tabular}

\caption{\textbf{Pixels left out by COCO-ReM account for most of the shift.} Groups of pixels on which matched COCO-ReM and LVIS masks differ, and each group's share of COCO-ReM's 4.5 AP shift (80 pairs, COCO--LVIS subset; brackets: 95\% bootstrap
intervals). Holes and occluders: left-out pixels that no COCO-ReM mask of the category covers and that lie in a hole of its mask or under another category's mask; the next two rows exclude them. Each share is measured on its own, so the four groups need not sum to 100. For the median object, 75\% of the area lies within 10 px of the outline.}
\label{tab:cutouts-main}
\end{table}

\paragraph{Why agreement does not reveal the direction.}
\label{sec:mechanism-theorem}
Suppose two models disagree on 100 pixels of an object and a set of labels differs from LVIS on 15 of them. If all 15 labels agree with the first model, its error count falls by one per pixel while the second model's rises by one. The first model thus gains 30 pixels relative to the second. If all 15 labels agree with the second model, it gains just as much. Both cases give the same count of 15 differing pixels. (Appendix~\ref{app:identity} states this as an exact identity for the pixel loss.)

The two repairs of COCO approximate these cases. They differ from LVIS by nearly the same amount but favor different models. Among pixels on which a relative of SAM and a detector disagree, each repair differs from LVIS on about 15\% for the median pair. In every one of the 80 pairs, most COCO-ReM departures from LVIS agree with the relative of SAM. Most Sama-COCO departures agree with the detector, again in every pair (Appendix~\ref{app:identity}).

Such consistent differences reflect an annotation convention. Which convention is preferable depends on the intended use of the mask. Here the refinement tool determines it, and some of the models being evaluated are related to that tool.

\section{A different tool favors a different family}
\label{sec:crossing}
\label{sec:lineage}

If the tool determines the convention, changing tools should change which models benefit. We refine the same COCO polygons with SAM and SegNext~\cite{liu2024-segnext}, using the same procedure with prompts specific to each tool. The share of mask area that differs from LVIS falls from 15.2\% for the polygons to 12.3\% with SAM and 13.4\% with SegNext. For each refinement, we measure the change in the gap between each tool's family and the eight detectors. Here the baseline is COCO's original polygons rather than LVIS. We represent SegNext's family with a second SegNext network trained separately from the one that refined the labels. We prompt it with boxes and masks from the same two detectors, so that again no model is scored against its own output. We use official mask AP on all of COCO val, and the comparison requires no independent labels.

\begin{table}[t]
\centering
\small
\begin{tabular}{@{}lcccc@{}}
\toprule
 & \multicolumn{2}{c}{COCO val} & \multicolumn{2}{c}{PASCAL VOC 2012} \\
\cmidrule(lr){2-3}\cmidrule(l){4-5}
Labels refined with & SAM's family & SegNext's family & SAM's family & SegNext's family \\
\midrule
SAM & \textbf{+5.50} [5.29, 5.74] & $-$0.07 [$-$0.19, 0.07] & \textbf{+4.91} [4.37, 5.35] & $-$0.12 [$-$0.28, 0.04] \\
SegNext & +0.84 [0.75, 0.94] & \textbf{+3.75} [3.60, 3.90] & +0.15 [0.07, 0.23] & \textbf{+0.32} [0.26, 0.40] \\
\bottomrule
\end{tabular}
\caption{\textbf{Each family gains most when its own tool refines the labels.} Change in the mean mask AP gap between each family and the eight detectors after refinement with the tool indicated in each row (AP points relative to the original labels, 95\% bootstrap intervals in brackets). SAM's family contributes 80 pairs and SegNext's family 16, using one SegNext network with boxes and masks from two detectors. We exclude the networks that refined the labels.}
\label{tab:tools}
\end{table}

\paragraph{Each family gains most from its own tool.}
With SAM refinement, the gap over the detectors increases by 5.5 AP for SAM's family and shows no significant change for SegNext's family. With SegNext refinement, the gap increases by 3.8 AP for SegNext's family and 0.8 for SAM's (Table~\ref{tab:tools}). Switching from SegNext-refined to SAM-refined labels increases the gap of SAM's family over SegNext's by 8.5 AP. We find the same pattern on PASCAL VOC~\cite{everingham2012-voc}. None of the models or tools was trained on VOC labels. SAM's family gains 4.9 AP from SAM and 0.2 from SegNext, and SegNext's family gains only from SegNext (0.3).

\paragraph{The effect remains with identical detections.}
To control for differences in detection, we compare ten pairs in which a relative of SAM uses exactly the detections and scores of the detector supplying its boxes, so that only the masks differ. Switching from SegNext-refined to SAM-refined labels still increases the gap in favor of SAM's family by 3.9 AP. We repeat this comparison for three other relatives of SegNext, SimpleClick~\cite{liu2023-simpleclick} and two RITM networks~\cite{sofiiuk2022-ritm}, which share SegNext's training data and code base but none of its trained weights. Given a detector's boxes and masks, all three gain 1.9 to 3.4 AP relative to that detector under SegNext-refined versus SAM-refined labels. The separately trained SegNext gains 4.5 AP (Appendix~\ref{app:tools}). When it refines labels, SegNext receives the polygon mask as an initial input, whereas SAM does not. Even with an empty initial mask for SegNext, switching from SegNext-refined to SAM-refined labels increases the gap of SAM's family over SegNext's by 7.5 AP (Appendix~\ref{app:tools}).

\begin{figure}[t]
\centering
\begin{minipage}[c]{0.55\linewidth}
\includegraphics[width=\linewidth]{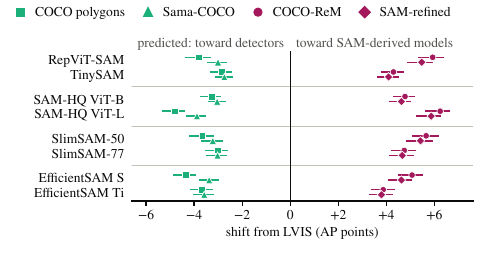}
\end{minipage}\hfill
\begin{minipage}[c]{0.42\linewidth}
\caption{\textbf{All eight held-out networks show the predicted direction of the shift.} Mean change from LVIS in each network's AP gap over the detectors (16 pairs per network, COCO--LVIS subset), with 95\% bootstrap intervals. The directions were
predicted before any of these networks was scored. Rows group networks by origin: distilled from SAM, SAM with an added module, pruned from SAM or pretrained on SAM features. SAM-refined: our own run of COCO-ReM's refiner.}
\label{fig:w5_heldout_shifts_small}
\end{minipage}
\end{figure}

\paragraph{Origin predicts the direction for held-out networks.}
\label{sec:lineage-predictions}
To test whether origin predicts the shift for new networks, we recorded the origins of eight further SAM-derived networks before scoring any of them: two distilled from SAM~\cite{shu2023-tinysam,wang2023-repvitsam}, two that add a module to it~\cite{ke2023-samhq}, two pruned from it~\cite{chen2023-slimsam} and two pretrained on its
features~\cite{xiong2023-efficientsam}. For each network we predicted the direction of the shift relative to the detectors under four sets of labels. We predicted that COCO-ReM and our own SAM-refined labels would favor the network, and COCO's polygons and Sama-COCO would favor the detectors. All eight networks show the predicted shifts under all four sets of labels (Figure~\ref{fig:w5_heldout_shifts_small}). For the pre-specified test, we considered rankings that were significant in opposite directions under a set of labels on all of COCO val and under LVIS. The direction matched our prediction in 64 of 64 cases. Appendix~\ref{app:heldout} also reports three stricter pixel-level tests whose criteria were only partly met. The networks share origins and images, so this result confirms the predicted direction without constituting eight independent trials. SAM~3~\cite{carion2025-sam3} shares training data and a task with SAM ViT-H but none of its weights. It shows the same pattern: switching from SegNext-refined to SAM-refined labels increases its gap over ViTDet-B by 4.6 AP.

\paragraph{An unrelated tool shifts the comparison least.}
By this reasoning the bias should be smallest for a tool that shares neither weights nor training labels with the models being evaluated. CascadePSP meets this condition for all models except two held-out networks, which share its training data (Appendix~\ref{app:rankings}). SegNext does not: like the detectors, it was trained on COCO's polygons, and its labels shift the comparison toward them by 2.5 AP. CascadePSP-refined labels reverse 6 of the 101 LVIS rankings, compared with 12 for the polygons. For the eight held-out networks, the corresponding counts are 2 of 119 and 25 of 119. Its shift of 1.0 AP toward the detectors is the smallest among the sets of labels in Figure~\ref{fig:plane}. This suggests using a refinement tool unrelated to the models being evaluated.

\section{Training on refined masks confers the advantage}
\label{sec:yardstick}

Networks are known to learn the annotation convention of their training masks. Detectors score higher when the evaluation labels follow the style of their training labels~\cite{zimmermann2023-samacoco}. Networks trained on COCO masks and networks trained on masks derived from LVIS each perform best relative to the other on their respective types of labels~\cite{kimhi2024-noisy}. SAM's authors also attribute SAM's low AP on COCO to what detectors learn from COCO's masks~\cite[\S{}7.4]{kirillov2023-segment}. We ask whether training labels alone can confer a family's advantage on an unrelated network, and how much of the resulting gain on a relabeled benchmark is also observed under independent labels.

\begin{figure}[t]
\centering
\includegraphics[width=\linewidth]{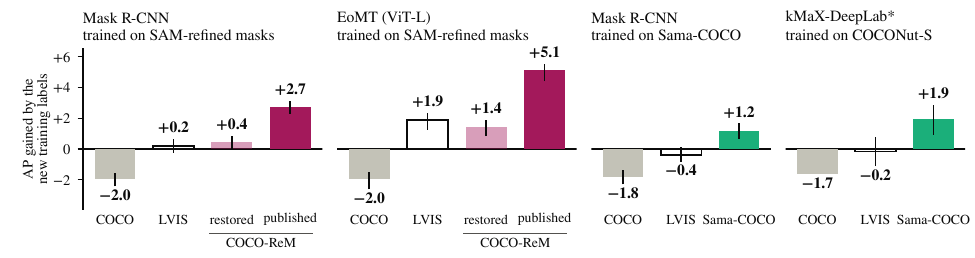}
\caption{\textbf{The measured gain from changing training labels depends on the evaluation labels.} Difference in mask AP between networks trained on new labels and on COCO's polygons, evaluated under COCO's polygons, LVIS and labels of the new kind (COCO--LVIS subset). \emph{Restored}: COCO-ReM after restoring, for matched objects, the pixels included in LVIS and left out by COCO-ReM.
Mask R-CNN results are means over two seeds. EoMT uses one run per set of labels. *kMaX-DeepLab uses checkpoints released by COCONut's authors, which we evaluate on Sama-COCO, one of COCONut-S's sources. Whiskers: 95\% bootstrap intervals over images, not computed for kMaX-DeepLab on COCO.}
\label{fig:home}
\end{figure}

\paragraph{Changing only the training masks.}
\label{sec:yardstick-swap}
For each of two seeds, we train Mask R-CNN~\cite{he2017-maskrcnn} (ResNet-50, 12 epochs) twice, once on COCO's polygons and once on masks of the same objects refined with SAM using COCO-ReM's released code. We keep boxes, classes, initialization and image order fixed within each pair and average over seeds (Appendix~\ref{app:swap}). Relative to the network trained on polygons, the network trained on refined masks scores 2.0 AP lower under COCO's polygons and 2.7 AP higher under COCO-ReM. Under LVIS the difference is 0.2 [$-$0.25, 0.67] (Figure~\ref{fig:home}).

\paragraph{The same pixels account for the surplus.}
The surplus over the gain measured under LVIS comes from the same pixels that favor SAM's family. Restoring the left-out pixels to COCO-ReM, as in Section~\ref{sec:mechanism}, reduces the gain from 2.7 to 0.4 AP, close to the gain under LVIS. These pixels therefore favor both SAM's relatives and a network trained on SAM's masks without inheriting its weights.

\paragraph{A stronger network shows the same effect.}
We repeat the experiment with EoMT~\cite{kerssies2025-eomt}, a plain vision transformer (ViT-L with DINOv2 weights~\cite{oquab2023-dinov2}) that outperforms our Mask R-CNN by 13 to 15 AP under LVIS. We train EoMT once on each set of masks. Training on refined masks reduces AP by 2.0 under COCO's polygons and increases it by 5.1 under COCO-ReM and 1.9 under LVIS. The change under COCO's polygons has the opposite sign to the change under LVIS, while the gain under COCO-ReM is almost three times as large. Here too, restoring the left-out pixels eliminates the surplus, reducing the gain under COCO-ReM to 1.4 AP.

\paragraph{The pattern is not specific to SAM.}
\label{sec:yardstick-coconut}
\label{sec:yardstick-sama}
Training the same Mask R-CNN on Sama-COCO gives a gain of 1.2 AP on Sama-COCO, a loss of 1.8 on COCO's polygons and no significant difference under LVIS. We find a similar pattern for the kMaX-DeepLab models trained by COCONut's authors~\cite{deng2024-coconut} on COCO and on their own relabeling of COCO, which builds on Sama-COCO (Appendix~\ref{app:coconut}). In all four pairs, changing the training labels reduces AP under the original labels and increases it under labels of the new kind. The change under LVIS falls between the two estimates. When evaluation switches from LVIS to COCO-ReM, FastSAM, a released YOLOv8 segmenter trained on SAM's masks, gains 2.4 to 3.0 AP more than the COCO-trained YOLO11 models (Appendix~\ref{app:heldout}).

\paragraph{Less than half of the gain holds under LVIS.}
Training on refined masks improves the transformer's mask AP by 1.9 under LVIS, compared with 5.1 under COCO-ReM. Boundary AP~\cite{cheng2021-boundaryiou}, which is more sensitive to contours, also shows gains under LVIS for both networks. For both networks and both measures, the gain under LVIS is less than half the gain under COCO-ReM. For Mask R-CNN and EoMT, respectively, the proportions are 8\% and 37\% in mask AP and 34\% and 27\% in boundary AP (Appendix~\ref{app:swap-boundary}). COCO-ReM's authors recommend training and evaluating on their refined labels. Under COCO-ReM, training ViTDet-B on these labels raises its AP from 50.5 to 55.2, above the 54.5 AP of a COCO-trained ViTDet-L three times its size~\cite[\S{}4.4]{singh2024-cocorem}. We have not scored these models. Such a comparison also requires evaluation on independent labels produced without the tool used to generate the training labels.

\section{Related work}
\label{sec:related}

\paragraph{Bias from model involvement in evaluation data.}
This bias arises when a system helps produce the data used to evaluate it. Pooled relevance judgments slightly favor the retrieval systems that contributed to the pool~\cite{zobel1998-reliable}. Translation systems score highest against their own post-edited output~\cite{popovic2016-postedits}, and the style of the reference translation alone can change their ranking~\cite{freitag2020-bleu}. Treebanks edited from a parser's output overestimate that parser's performance~\cite{berzak2016-anchoring}. Language models used as judges favor their own generations~\cite{panickssery2024-llm} and students trained on data from related models~\cite{li2025-preference}, and a test set written by a model favors that model~\cite{xu2025-when}. Labels obtained by human review of a model's suggestions also inflate that model's scores~\cite{schroeder2025-just}. In these cases the favored system helped to make the test or shares an origin with the judge. We exclude the network that drew the labels, yet its relatives and networks trained on its output still benefit. Independent human annotations of the same images allow us to measure the size of the advantage. The crossed designs of Li et al.~\cite{li2025-preference} and Awuni et al.~\cite{awuni2026-who} are the closest precedents for our experiment switching refinement tools.

\paragraph{Relabeled vision benchmarks.}
COCO-ReM's authors attribute changes in detector rankings to architecture. Their comparison includes no segmenter derived from SAM~\cite{singh2024-cocorem}. Using one detector per set of labels, Sama-COCO's authors conclude that networks learn the style of the annotations~\cite{zimmermann2023-samacoco}. Megli\v{c} et al.\ report the same finding for prostate MRI~\cite{meglic2023-labelset}. Kimhi et al.~\cite{kimhi2024-noisy} call the resulting reversal in model rankings the Noisy Validation Illusion. The two COCO studies evaluate models on held-out labels of the types used for training. Independent labels of a third origin, such as those of Megli\v{c} et al., distinguish improvements learned by the network from gains specific to the evaluation labels. In COCONut's published results, two models change places between COCO and their relabeled validation set~\cite{deng2024-coconut}; under LVIS we find no significant difference between them (Appendix~\ref{app:coconut}). Penquitt et al.~\cite{penquitt2026-object} find largely stable model rankings after human re-annotation of boxes on four detection benchmarks. Our results show why rankings need not remain stable when a model revises the labels. Work on label errors treats new labels as corrections~\cite{northcutt2021-pervasive,beyer2020-we,shankar2020-evaluating,vasudevan2022-when}. Corrections made with a model can also favor particular models.

\section{What a relabeled benchmark should report}
\label{sec:maintainer}

Refined labels are worth having, but they cannot referee alone between a model that shares their origin and one that does not. Three measures guard against this: state the origin of the labels, refine with a tool unrelated to the models under test, and check the comparisons that matter on labels of another origin.

\paragraph{State the origin of the labels.}
For each label, benchmark maintainers should document the tool, the earlier labels it used, the prompts and any human review. They should also identify model families related to the tool, including models trained on its output. Readers can then identify comparisons between models related and unrelated to the tool. Every ranking reversed by COCO-ReM in Section~\ref{sec:agreement} involves such a comparison.

\paragraph{Use an unrelated refinement tool.}
If refinement requires a model, the safer choice is one unrelated to the models being evaluated (Section~\ref{sec:crossing}). For existing labels, evaluating a second refinement by an unrelated tool requires no additional annotation and reveals which comparisons depend on the tool.

\paragraph{Check comparisons on independent labels.}
A few hundred independently annotated images can establish the sign of most comparisons. With 400 images from the COCO--LVIS subset, about 80\% of the 124 rankings among the models in Section~\ref{sec:agreement} and SAM ViT-H are significant. Fewer than 1\% of these have the wrong sign relative to LVIS on the full subset. A sample of this size misses many reversals, however. It detects an average of 8 rankings reversed by COCO-ReM, compared with 13 for 1,600 images and 16 for all images, where SAM ViT-H adds three to the 13 of Section~\ref{sec:agreement} (Appendix~\ref{app:rankings}).

\paragraph{Scope.}
\label{sec:boundaries}
Our evidence covers instance masks on COCO and VOC. Two tools have relatives among the models we evaluate, and one does not. In released models, a shared origin and a shared convention occur together. The training experiments separate these factors in one direction only: a network can acquire the advantage by learning the tool's convention without inheriting its weights. We tested two architectures, one with two seeds and one with a single run. Our intervals reflect variation across samples of images and exclude variation across runs. For ImageNet-ReaL~\cite{beyer2020-we}, where models only propose class names and annotators choose among them, we predicted the same bias but found no evidence of it in the published accuracies.

\paragraph{Availability.}
The labels and models used for Figure~\ref{fig:first} and Table~\ref{tab:cutouts-main} are publicly available, so both results can be recomputed without additional material from us. We will release our code, with a tool that compares two models under several sets of labels.

\paragraph{Conclusion.}
\label{sec:conclusion}
COCO was repaired twice, and both repairs brought its masks closer to careful annotation. The human repair also brought the rankings of models closer. The repair with SAM eliminated twelve reversals and introduced thirteen others, every one in favor of SAM's relatives. The cause is specific: the pixels that COCO-ReM leaves out account for 92\% of the shift and for most of the gain that it reports for the two networks we trained on refined masks. Agreement with careful annotation therefore does not show that a benchmark is neutral. A benchmark relabeled with a model should name the tool, refine where it can with one unrelated to the models it ranks, and confirm rankings across families on independent labels. As foundation models draw more of the labels on which the field
trains and tests, whose labels they are becomes part of what a benchmark measures.

\section*{Use of AI tools}
We used large language models extensively. Claude Code (Anthropic) helped to plan experiments, wrote code, ran analyses, drafted and edited the text, and searched the literature. Models from OpenAI (GPT, Codex) and Google (Gemini) reviewed plans and drafts. Every reported number comes from code run on the data and none from an LLM, and no LLM altered a dataset. The authors
directed the study, decided its experiments and claims, reviewed all results and text, and take full responsibility.

\FloatBarrier

\clearpage
\appendix
\counterwithin*{figure}{section}
\counterwithin*{table}{section}
\renewcommand{\thefigure}{\thesection\arabic{figure}}
\renewcommand{\theHfigure}{\thesection.\arabic{figure}}
\renewcommand{\thetable}{\thesection\arabic{table}}
\renewcommand{\theHtable}{\thesection.\arabic{table}}
\renewcommand{\topfraction}{0.9}\renewcommand{\bottomfraction}{0.6}\renewcommand{\textfraction}{0.07}
\renewcommand{\floatpagefraction}{0.75}\setcounter{topnumber}{4}\setcounter{bottomnumber}{3}\setcounter{totalnumber}{6}
\section{Why agreement does not reveal the direction}
\label{app:identity}

Let masks be vectors of zeros and ones over the pixels of a benchmark, and let the pixel loss $R_L(M)$ of a model with masks $M$ count the pixels on which $M$ and the labels $L$ differ. For models $j$ and $k$ write $\Delta R_L=R_L(M_j)-R_L(M_k)$, and let $T$ be a second set of labels, here LVIS. On pixels where the two models disagree, every departure of $L$ from $T$ agrees with exactly one model. Let $N_j$ and $N_k$ count the departures that agree with $M_j$ and $M_k$, respectively. Then
\[
\Delta R_T-\Delta R_L=2\,(N_j-N_k).
\]

\emph{Proof.} On pixels where the models agree, a departure changes both losses by the same amount. On a disputed pixel where $L$ departs from $T$ and $M_j=L$, model $j$ is wrong and $k$ right under $T$, and the reverse holds under $L$, so the pixel contributes $+1$ to $\Delta R_T$ and $-1$ to $\Delta R_L$. If $M_k=L$ the signs are exchanged. Summing over the
departures gives the result. \hfill$\square$

The absolute change is bounded by $2(N_j+N_k)$, twice the number of departures on disputed pixels. Overall agreement gives a looser bound of twice the total number of departures. Neither bound determines the sign. The identity is exact for pixel loss. Average precision compares masks using IoU thresholds. The identity therefore provides an explanation of the AP shifts without proving them. We measure each shift directly in AP in the main text.

\paragraph{Pixel agreement with the two model families.} On the COCO--LVIS subset, we take the union of each model's detection masks with scores above 0.5 for each image and category. Among pixels where a relative of SAM and a detector disagree, the median proportion that differs from LVIS is 15.2\% for COCO-ReM and 14.8\% for Sama-COCO (80 pairs). With $j$ denoting the relative of SAM, the net share of these departures, $(N_j-N_k)/(N_j+N_k)$, is
positive in all 80 pairs under COCO-ReM (median +0.47) and negative in all 80 under Sama-COCO (median $-$0.28).

\section{Labels, tools and models}
\label{app:setup}

\subsection{Labels and refinement tools}
Table~\ref{tab:references} lists the sets of labels in this paper. We created five additional sets of labels by varying the tool, its inputs and the starting labels.

\begin{table}[!htbp]
\centering
\small
\setlength{\tabcolsep}{4pt}
\begin{tabular}{@{}>{\raggedright\arraybackslash}p{0.23\linewidth}>{\raggedright\arraybackslash}p{0.35\linewidth}cc>{\raggedright\arraybackslash}p{0.21\linewidth}@{}}
\toprule
Labels & Made by & SAM & Annotators & Role \\
\midrule
\multicolumn{5}{@{}l}{\emph{Published}} \\
\textcolor[HTML]{1BAF7A}{\rule{0.8ex}{0.8ex}}\enspace COCO polygons & annotators, from scratch~\cite{lin2014-coco} & no & drawn & the original labels \\
\textcolor[HTML]{1BAF7A}{\rule{0.8ex}{0.8ex}}\enspace Sama-COCO & annotators revising the polygons~\cite{zimmermann2023-samacoco} & no & revised & human-revised labels \\
\textcolor[HTML]{A3195B}{\rule{0.8ex}{0.8ex}}\enspace COCO-ReM & SAM ViT-H refining the polygons, about 6,000 LVIS masks and 1,000 detector masks, then inspection~\cite{singh2024-cocorem} & yes & inspected$^\dagger$ & published SAM refinement \\
\textcolor[HTML]{0B0B0B}{\rule{0.8ex}{0.8ex}}\enspace LVIS & annotators, from scratch, before SAM~\cite{gupta2019-lvis} & no & drawn & independent labels \\
\addlinespace
\multicolumn{5}{@{}l}{\emph{Built here}} \\
\textcolor[HTML]{A3195B}{\rule{0.8ex}{0.8ex}}\enspace SAM-refined & COCO-ReM's released refiner on the polygons & yes & no & comparison of tools, SAM \\
\textcolor[HTML]{2A78D6}{\rule{0.8ex}{0.8ex}}\enspace SegNext-refined & SegNext~\cite{liu2024-segnext} refining the polygons by the same procedure & no & no & comparison of tools, SegNext \\
\textcolor[HTML]{2A78D6}{\rule{0.8ex}{0.8ex}}\enspace mask-free SegNext & SegNext without the polygon as input & no & no & control for the mask input \\
\textcolor[HTML]{1BAF7A}{\rule{0.8ex}{0.8ex}}\enspace CascadePSP-refined & CascadePSP~\cite{cheng2020-cascadepsp} refining the polygons & no & no & a tool without relatives \\
\textcolor[HTML]{A3195B}{\rule{0.8ex}{0.8ex}}\enspace SAM-refined LVIS & the same refiner on LVIS's instances & yes & no & other starting labels \\
\bottomrule
\end{tabular}
\caption{\textbf{Sets of labels on COCO val2017.} \emph{SAM}: SAM drew the masks. \emph{Annotators}: annotators drew, revised or inspected them. $^\dagger$About 900 masks were redrawn with point prompts. Colored squares identify the labels in the figures.}
\label{tab:references}
\end{table}

Starting from COCO's polygons, each tool refines one mask for each of the 36,335 non-crowd instances in COCO val. If the result is empty, we retain COCO's mask. For masks larger than 1,000 px, COCO-ReM's cleanup then fills holes and removes islands smaller than 100 px each.
\begin{itemize}[nosep]
\item \emph{SAM-refined}: COCO-ReM's refiner, unchanged (github.com/kdexd/coco-rem, 73e3836), whose SAM ViT-H was trained on SA-1B with no COCO or LVIS masks. SAM first receives the polygon's box, with each side displaced outward by the magnitude of Gaussian noise (standard deviation 10\% of the side, at most 10 px in SAM's 1,024 frame). We then add two points, one per step, at pixels where the previous output differs from the polygon. We use ten trials and a majority vote (the box alone for six categories).
\item \emph{SegNext-refined}: SegNext ViT-B sax2~\cite{liu2024-segnext} (github.com/uncbiag/SegNext, 4c45ce8), trained for 90 epochs on COCO train polygons and LVIS train masks (so LVIS is not neutral between the two tools), without fine-tuning on HQSeg-44K or using any val2017 images. We apply the same refinement steps as for SAM. We encode the box as four negative clicks at its corners and each point as a click labeled according to the polygon. The mask channel contains the polygon mask at the first step and the previous output at subsequent steps.
\item \emph{Mask-free SegNext}: the same clicks, with the mask channel initially empty to match SAM's lack of an initial mask.
\item \emph{CascadePSP-refined}: CascadePSP~\cite{cheng2020-cascadepsp} refines the polygon mask using the image, without a box, points or voting (github.com/hkchengrex/CascadePSP, 481847c). It was trained on MSRA-10K, DUTS, ECSSD and FSS-1000, with no COCO, LVIS, SA-1B or DIS images.
\item \emph{SAM-refined LVIS}: COCO-ReM's refiner run unchanged on LVIS's 6,459 instances of the COCO--LVIS subset.
\end{itemize}

\subsection{Models}
Table~\ref{tab:S-B2} gives the origin and the training data of each network. Models in SAM's family use boxes from ViTDet-B or Mask R-CNN v1. For SegNext's family, we encode each box as four negative clicks at its corners and provide the detector's mask through the mask channel in a single pass. Comparisons with the eight detectors yield 80 pairs for SAM's family, 16 for the separately trained SegNext and 128 for the eight held-out networks. Comparisons among detectors yield 28 pairs. In ten pairs a relative of SAM and the detector supplying its boxes use identical detections. We exclude the networks that drew the labels from all these pairs.

\begingroup\footnotesize\setlength{\tabcolsep}{3pt}\setlength{\LTpre}{\bigskipamount}\setlength{\LTpost}{\medskipamount}
\begin{longtable}{@{}>{\raggedright\arraybackslash}p{100pt}>{\raggedright\arraybackslash}p{78pt}>{\raggedright\arraybackslash}p{\dimexpr\textwidth-178pt-4\tabcolsep\relax}@{}}
\caption{\textbf{Models and training data.} Origin gives the family or, for a held-out network, the group recorded before scoring. Training data are identified from each model's paper or released weights.}\label{tab:S-B2}\\
\toprule
Model & Origin & Training data \\
\midrule
\endfirsthead
\toprule
Model & Origin & Training data \\
\midrule
\endhead
Detectron2 Mask R-CNN & detector & COCO train2017 (Detectron2's weights); ResNet-50 FPN~\cite{he2017-maskrcnn} \\
Mask2Former R50 & detector & COCO train2017~\cite{cheng2022-mask2former}; ImageNet-1K ResNet-50 \\
Mask2Former Swin-L & detector & COCO train2017~\cite{cheng2022-mask2former}; ImageNet-22K Swin-L \\
Mask R-CNN v1 & detector & COCO train2017 (torchvision's COCO\_V1 weights); ResNet-50 FPN~\cite{he2017-maskrcnn} \\
Mask R-CNN v2 & detector & COCO train2017 (torchvision's v2 recipe); ResNet-50 FPN~\cite{he2017-maskrcnn} \\
ViTDet-B & detector & COCO train2017~\cite{li2022-vitdet}; ViT-B MAE-pretrained on ImageNet-1K without labels \\
YOLO11m, YOLO11x & detector & COCO train2017 (Ultralytics' weights)~\cite{jocher2024-yolo11} \\
FastSAM-x & SAM & YOLOv8-seg trained on 2\% of SA-1B~\cite{zhao2023-fastsam} \\
MobileSAM & SAM & encoder distilled from SAM ViT-H's on 1\% of SA-1B, with SAM's mask decoder~\cite{zhang2023-mobilesam} \\
SAM 2.1 B+, SAM 2.1 L & SAM & SA-1B, the SA-V videos and internally licensed video~\cite{ravi2024-sam2} \\
SAM ViT-B, SAM ViT-H & SAM & SA-1B, MAE-pretrained encoders~\cite{kirillov2023-segment}; SAM ViT-H drew COCO-ReM and our SAM-refined labels \\
SegNext ViT-B, two blocks & SegNext & drew the SegNext-refined labels; COCO train polygons and LVIS train masks; no val2017 image \\
SegNext ViT-B, one block & SegNext & the same data for 90 epochs, trained separately, not a fine-tune; no val2017 image \\
SAM 3~\cite{carion2025-sam3} & held-out, SAM 3 & SAM 2-style decoder on a Perception Encoder backbone; SA-1B images and SA-Co data, whose sources include Visual Genome but neither COCO nor LVIS; no SAM ViT-H weight or distillation \\
SAM-HQ ViT-B, ViT-L~\cite{ke2023-samhq} & held-out, SAM plus module & SAM ViT-B (weights equal to ours) or ViT-L, frozen, plus an HQ module trained on HQSeg-44K: DIS5K-TR, ThinObject5K-TR, FSS-1000, DUTS-TR, DUTS-TE, ECSSD, MSRA-10K \\
EfficientSAM-Ti, -S~\cite{xiong2023-efficientsam} & held-out, SAM-feature pretrained & pretrained on ImageNet-1K to reconstruct SAM ViT-H's image features, then trained on SA-1B \\
TinySAM~\cite{shu2023-tinysam} & held-out, distilled & full-stage distillation from SAM ViT-H on SA-1B \\
RepViT-SAM~\cite{wang2023-repvitsam} & held-out, distilled & RepViT encoder distilled from SAM ViT-H's on SA-1B, with SAM's prompt encoder and mask decoder \\
SlimSAM-50, -77~\cite{chen2023-slimsam} & held-out, pruned & SAM ViT-B pruned 50\% or 77\% and distilled from it on part of SA-1B \\
\bottomrule
\end{longtable}
\endgroup

\subsection{Evaluation}
\label{app:domains}
The \emph{COCO--LVIS subset} consists of 4,134 image--category pairs (\emph{cells}) across 3,211 images. LVIS marks these cells as exhaustively annotated, and COCO-ReM's masks in these cells were refined from COCO's rather than from LVIS's. We compute mask AP with COCO's evaluator restricted to these cells. We discard labels and detections outside the cells, retain every detection inside them, map LVIS categories one to one to COCO categories and recompute areas from the masks. Detections and scores are the same under every set of labels. Unless stated otherwise, intervals are 95\% intervals from 2,000 resamples of the images.

For each set of labels in Figure~\ref{fig:plane}, Table~\ref{tab:ex12_agreement} reports agreement with LVIS and the AP gap between SAM's family and the detectors. Compared with COCO's polygons, COCO-ReM improves mean instance IoU with LVIS by +0.0477 [0.0449, 0.0506]. Agreement improves for small, medium and large instances, under Boundary IoU, and in 71 of the 72 categories with at least 20 instances.
Table~\ref{tab:w2_rank_table} gives the official mask AP of 24 models on COCO val.

\begin{table}[!htbp]
\centering
{\footnotesize\setlength{\tabcolsep}{3pt}\begin{tabular}{@{}lccccr@{}}
\toprule
 & \multicolumn{2}{c}{Agreement with LVIS} & \multicolumn{3}{c}{Gap of SAM's family over the detectors} \\
\cmidrule(lr){2-3}\cmidrule(l){4-6}
Labels & Differs (\% of union) & Instance IoU & Mean gap & Change from LVIS & Leads \\
\midrule
\multicolumn{6}{@{}l}{\emph{Made without SAM}} \\
\hspace{0.6em}COCO polygons & 15.2 [14.0, 16.5] & 0.796 [0.790, 0.802] & $-$6.23 [$-$6.59, $-$5.58] & $-$3.43 [$-$3.89, $-$3.03] & 15 \\
\hspace{0.6em}Sama-COCO & 11.0 [10.0, 12.0] & 0.805 [0.796, 0.813] & $-$5.36 [$-$5.72, $-$4.71] & $-$2.56 [$-$2.95, $-$2.23] & 22 \\
\hspace{0.6em}SegNext-refined & 13.4 [12.2, 14.7] & 0.806 [0.798, 0.812] & $-$5.26 [$-$5.66, $-$4.56] & $-$2.46 [$-$2.97, $-$2.01] & 20 \\
\hspace{0.6em}CascadePSP-refined & 12.8 [11.6, 14.2] & 0.821 [0.814, 0.827] & $-$3.79 [$-$4.19, $-$3.07] & $-$0.99 [$-$1.44, $-$0.55] & 23 \\
\hspace{0.6em}LVIS & -- & -- & $-$2.80 [$-$3.16, $-$2.10] & -- & 28 \\
\addlinespace
\multicolumn{6}{@{}l}{\emph{Made with SAM}} \\
\hspace{0.6em}SAM-refined LVIS & 7.2 [6.5, 8.0] & 0.892 [0.887, 0.896] & +1.32 [0.97, 2.02] & +4.12 [3.82, 4.44] & 44 \\
\hspace{0.6em}SAM-refined & 12.3 [11.2, 13.5] & 0.839 [0.832, 0.845] & +1.24 [0.86, 1.88] & +4.03 [3.57, 4.44] & 46 \\
\hspace{0.6em}COCO-ReM & 10.2 [9.4, 11.1] & 0.844 [0.837, 0.850] & +1.70 [1.31, 2.32] & +4.50 [4.03, 4.90] & 46 \\
\bottomrule
\end{tabular}
}
\caption{\textbf{Mask agreement with LVIS and AP gaps on the COCO--LVIS subset.} \emph{Differs}: the share of the two masks' union, pooled over the cells, on which a set of labels differs from LVIS. \emph{Instance IoU}: mean IoU between each of the 6,459 LVIS instances and its matched mask. Matching maximizes total IoU per cell, and unmatched instances count as 0. \emph{Mean gap}: mask AP of the 10 models of SAM's family minus that of the 8 detectors, over 80 pairs; \emph{leads}: pairs in which the model of SAM's family is ahead. Brackets: 95\% image-bootstrap intervals. Differences are computed before rounding.}
\label{tab:ex12_agreement}
\end{table}

\begin{table}[!htbp]
\centering
{\footnotesize\setlength{\tabcolsep}{4pt}\setlength{\tabcolsep}{3pt}\begin{tabular}{@{}lccccc@{}}
\toprule
 & COCO & Sama- & COCO- & SAM- & SegNext- \\
Model & polygons & COCO & ReM & refined & refined \\
\midrule
Mask2Former Swin-L & 49.6 (1) & 50.6 (1) & 56.3 (2) & 57.5 (2) & 52.7 (2) \\
ViTDet-B & 45.9 (2) & 45.8 (3) & 50.5 (6) & 52.1 (5) & 48.1 (5) \\
SegNext on ViTDet-B & 43.9 (3) & 43.3 (8) & 48.2 (9) & 49.7 (8) & 51.9 (3) \\
SegNext\ddag{} on ViTDet-B & 43.8 (4) & 43.2 (9) & 47.9 (10) & 49.3 (10) & 53.0 (1) \\
SAM 2.1 L on ViTDet-B & 43.6 (5) & 45.9 (2) & 55.3 (4) & 56.3 (4) & 49.2 (4) \\
Mask2Former R50 & 43.4 (6) & 43.8 (7) & 48.3 (7) & 49.8 (7) & 46.9 (8) \\
SAM ViT-H\dag{} on ViTDet-B & 43.2 (7) & 45.6 (4) & 59.8 (1) & 61.3 (1) & 46.7 (9) \\
SAM 2.1 B+ on ViTDet-B & 43.1 (8) & 45.1 (5) & 55.4 (3) & 56.6 (3) & 48.0 (6) \\
YOLO11x & 42.1 (9) & 43.8 (6) & 43.4 (15) & 44.8 (15) & 47.1 (7) \\
Mask R-CNN v2 & 41.7 (10) & 42.9 (10) & 44.6 (12) & 46.1 (12) & 44.2 (11) \\
YOLO11m & 40.0 (11) & 41.3 (11) & 41.0 (16) & 42.4 (16) & 44.9 (10) \\
MobileSAM on ViTDet-B & 38.7 (12) & 39.8 (13) & 47.5 (11) & 48.8 (11) & 42.9 (12) \\
SAM ViT-B on ViTDet-B & 38.3 (13) & 39.9 (12) & 50.9 (5) & 52.0 (6) & 41.9 (13) \\
Detectron2 Mask R-CNN & 37.2 (14) & 36.4 (17) & 39.4 (19) & 41.0 (19) & 39.0 (18) \\
SAM 2.1 L on Mask R-CNN & 35.9 (15) & 37.4 (15) & 44.2 (13) & 45.4 (14) & 40.4 (15) \\
SAM ViT-H\dag{} on Mask R-CNN & 35.7 (16) & 37.5 (14) & 48.2 (8) & 49.4 (9) & 38.8 (20) \\
SAM 2.1 B+ on Mask R-CNN & 35.3 (17) & 36.6 (16) & 44.2 (14) & 45.4 (13) & 39.2 (17) \\
FastSAM-x on ViTDet-B & 35.0 (18) & 36.2 (18) & 41.0 (17) & 42.2 (17) & 38.9 (19) \\
Mask R-CNN & 34.6 (19) & 34.4 (19) & 36.1 (23) & 37.4 (22) & 37.2 (21) \\
SegNext on Mask R-CNN & 34.3 (20) & 33.4 (20) & 36.3 (21) & 37.6 (21) & 40.2 (16) \\
SegNext\ddag{} on Mask R-CNN & 34.2 (21) & 33.3 (21) & 36.0 (24) & 37.3 (24) & 40.8 (14) \\
MobileSAM on Mask R-CNN & 32.6 (22) & 33.2 (22) & 39.1 (20) & 40.4 (20) & 35.9 (22) \\
SAM ViT-B on Mask R-CNN & 31.6 (23) & 32.8 (23) & 41.0 (18) & 42.1 (18) & 34.6 (24) \\
FastSAM-x on Mask R-CNN & 31.2 (24) & 32.4 (24) & 36.2 (22) & 37.4 (23) & 34.6 (23) \\
\bottomrule
\end{tabular}
}
\caption{\textbf{24 models under five sets of labels.} Official mask AP on COCO val (rank among the 24), ordered by rank under COCO's polygons. Prompted models are named with the detector whose boxes they use. \dag\,Drew COCO-ReM and the SAM-refined labels. \ddag\,Drew the SegNext-refined labels.}
\label{tab:w2_rank_table}
\end{table}

\section{Rankings}
\label{app:rankings}

\paragraph{Reversals.} Table~\ref{tab:rankings} counts reversals for each set of labels on the main panel (the 10 models in SAM's family and the 8 detectors) and the held-out panel (the eight held-out networks using two box sources and the same detectors). We count a ranking if the gap is significant under LVIS. A reversal occurs when the gap has the opposite sign under the other labels. COCO-ReM's 13 reversals on the main panel are all significant under COCO-ReM as well. We counted reversals after obtaining the scores. We use Kendall's $\tau$ to compare each panel's full ranking with its ranking under LVIS. Relative to the polygons, Sama-COCO improves agreement ($\tau$ higher by 0.09 [0.04, 0.12] and 0.06 [0.03, 0.09] on the main and held-out panels, respectively). COCO-ReM shows no improvement over the polygons ($-$0.11 [$-$0.13, 0.01] and $-$0.01 [$-$0.09, 0.04]).
No model takes weights or labels from CascadePSP, but the added module of the two SAM-HQ networks was trained on all four of its training sets, among others. After excluding SAM-HQ, CascadePSP-refined labels reverse 1 of 87 rankings on the held-out panel, compared with 16 for the polygons.

\begin{table}[!htbp]
\centering
{\footnotesize\setlength{\tabcolsep}{4pt}\begin{tabular}{@{}lccccccc@{}}
\toprule
 & & \multicolumn{3}{c}{Main panel} & \multicolumn{3}{c}{Held-out panel} \\
\cmidrule(lr){3-5}\cmidrule(l){6-8}
Labels & Differs (\%) & Reversed & toward & $\tau$ & Reversed & toward & $\tau$ \\
\midrule
\multicolumn{8}{@{}l}{\emph{Made without SAM}} \\
\quad COCO polygons & 15.2 & 12 & 12 / 0 & 0.80 [0.73, 0.82] & 25 & 25 / 0 & 0.77 [0.73, 0.80] \\
\quad SegNext-refined & 13.4 & 8 & 7 / 0 / 1 & 0.84 [0.78, 0.87] & 20 & 20 / 0 & 0.79 [0.75, 0.83] \\
\quad CascadePSP-refined & 12.8 & 6 & 5 / 1 & 0.88 [0.83, 0.91] & 2 & 2 / 0 & 0.94 [0.91, 0.97] \\
\quad Sama-COCO & 11.0 & 5 & 5 / 0 & 0.90 [0.80, 0.91] & 17 & 17 / 0 & 0.83 [0.79, 0.86] \\
\addlinespace
\multicolumn{8}{@{}l}{\emph{Made with SAM}} \\
\quad SAM-refined & 12.3 & 13 & 0 / 13 & 0.70 [0.69, 0.78] & 25 & 0 / 25 & 0.75 [0.72, 0.80] \\
\quad COCO-ReM & 10.2 & 13 & 0 / 13 & 0.70 [0.67, 0.76] & 24 & 0 / 24 & 0.76 [0.71, 0.80] \\
\quad SAM-refined LVIS & 7.2 & 11 & 0 / 11 & 0.73 [0.69, 0.79] & 23 & 0 / 23 & 0.78 [0.73, 0.80] \\
\bottomrule
\end{tabular}
}
\caption{\textbf{Reversals of LVIS rankings under each set of labels.} \emph{Differs}: share of the combined mask area on which the labels differ from LVIS. \emph{Reversed}: number of reversals among rankings significant under LVIS (101 of 108 pairs on the main panel, 119 of 128 on the held-out panel). \emph{Toward}: number of reversals in favor of a detector / of a relative of SAM / between two detectors (one case). Brackets: 95\% image-bootstrap intervals.}
\label{tab:rankings}
\end{table}

\paragraph{Leave-one-out analysis.} The shift in AP does not rest on any single network, detector or source of boxes (Table~\ref{tab:ex13_leave_one_out}).

\begin{table}[!htbp]
\centering
{\footnotesize\setlength{\tabcolsep}{4pt}\begin{tabular}{@{}lccc@{}}
\toprule
Left out & Shift to COCO-ReM & SAM's family & SegNext's family \\
\midrule
All models & +4.50 [4.03, 4.90] & +4.66 [4.40, 4.95] & $-$3.82 [$-$4.04, $-$3.56] \\
One SAM network out (5) & 4.10 to 5.27 & 3.98 to 5.42 & -- \\
One detector out (8) & 4.31 to 4.67 & 4.11 to 5.15 & $-$4.37 to $-$3.34 \\
Mask R-CNN's boxes out & +5.19 [4.67, 5.64] & +5.58 [5.29, 5.87] & $-$3.64 [$-$3.91, $-$3.33] \\
ViTDet-B's boxes out & +3.81 [3.31, 4.27] & +3.74 [3.48, 4.05] & $-$4.01 [$-$4.23, $-$3.74] \\
Interval end nearest 0 & 3.31 & 3.48 & $-$3.09 \\
\bottomrule
\end{tabular}
}
\caption{\textbf{Leave-one-out analysis.} Mean per pair, in AP points: the shift from LVIS to COCO-ReM on the COCO--LVIS subset, and the change of each family's gap over the detectors from SegNext-refined to SAM-refined labels on COCO val (Appendix~\ref{app:tools}). When we exclude a detector as a box source, we retain it as a comparison model. Ranges cover the models left out in turn. Brackets give 95\% intervals in the first column and 98.3\% intervals elsewhere.}
\label{tab:ex13_leave_one_out}
\end{table}

\paragraph{Checking rankings on a small sample of images.}
\label{app:audit}
We draw 200 random samples of $m$ images from the COCO--LVIS subset. In each sample we use LVIS masks to check the 124 rankings on the main panel with SAM ViT-H included. A published ranking is confirmed if the sample ranks the pair significantly in the same direction, reversed if significantly in the opposite direction, and open otherwise (Table~\ref{tab:audit}, which counts such rankings per sample).

\begin{table}[!htbp]
\centering\footnotesize\setlength{\tabcolsep}{6pt}
\begin{tabular}{@{}rccccc@{}}
\toprule
 & \multicolumn{2}{c}{Significant under LVIS (\%)} & \multicolumn{3}{c}{Confirmed / reversed} \\
\cmidrule(lr){2-3}\cmidrule(l){4-6}
Images & correct sign & wrong sign & COCO polygons & Sama-COCO & COCO-ReM \\
\midrule
200   & 73.3 & 0.76 &  81.5 / 10.3 &  87.4 / 4.4 & 86.2 / 5.7  \\
400   & 79.8 & 0.41 &  87.9 / 11.6 &  94.8 / 4.7 & 91.3 / 8.2  \\
800   & 85.5 & 0.22 &  92.8 / 13.5 & 100.9 / 5.4 & 95.0 / 11.2 \\
1,600 & 89.1 & 0.04 &  95.6 / 14.9 & 104.5 / 6.1 & 97.2 / 13.3 \\
3,211 (all) & -- & -- & 99 / 16 & 108 / 7    & 99 / 16     \\
\bottomrule
\end{tabular}
\caption{\textbf{Most comparisons are significant with a few hundred images.} Results for 124 rankings by mask AP, averaged over 200 samples with 200 bootstrap resamples each. Correct and wrong signs refer to LVIS on all 3,211 images; confirmed and reversed counts compare each sample's LVIS ranking with the ranking under the named labels.}
\label{tab:audit}
\end{table}

\section{What COCO-ReM leaves out}
\label{app:cutouts}

\paragraph{Shares.} Within each cell of the COCO--LVIS subset, we match LVIS and COCO-ReM instances one to one to maximize total mask IoU. We retain the 6,331 pairs with IoU of at least 0.1. For a group $G$ of pixels where the matched masks differ, we make two edits. Replacing COCO-ReM's values on $G$ with LVIS's gives $\text{ReM}_G$. Replacing LVIS's values on $G$ with COCO-ReM's gives $\text{LVIS}_G$. We leave predictions and unmatched instances unchanged and rematch detections to the edited masks. With $s(L)$ the mean shift over the 80 pairs under labels $L$, the share of $G$ is
\[
\frac{\bigl[s(\text{ReM})-s(\text{ReM}_G)\bigr]+s(\text{LVIS}_G)}{2\,s(\text{ReM})},
\]
the Shapley value of $G$ in a two-player game against all other differences between the two sets. To identify holes and occluders, we first select pixels of an LVIS instance that no COCO-ReM instance in the cell covers. We retain pixels that lie either inside the cell's COCO-ReM mask after filling its holes or inside a mask of another category in the COCO or LVIS annotations. Because the definition uses existing masks, it can include a corrected boundary between two objects and misses unannotated occluders. Distances
are measured from the outline of LVIS's mask of the cell. We fixed this definition, the statistic and its interval before scoring any edited labels, and split the remaining pixels by distance and sign afterwards. The two orders of editing agree
within two points for holes and occluders, and every alternative definition gives a share between 23\% and 39\% (Table~\ref{tab:cutouts}).

\begin{table}[!htbp]
\centering
{\footnotesize\setlength{\tabcolsep}{5pt}\begin{tabular}{@{}lcccc@{}}
\toprule
 & Share of & \multicolumn{3}{c}{Share of the shift (\%)} \\
\cmidrule(l){3-5}
Pixels & pixels (\%) & edited COCO-ReM & edited LVIS & mean \\
\midrule
\multicolumn{5}{@{}l}{\emph{Four groups that split the differing pixels}} \\
\quad left out, holes and occluders & 22 & 38 [33, 43] & 37 [32, 42] & 38 [32, 42] \\
\quad left out, within 10 px of the outline & 30 & 44 [40, 49] & 42 [39, 48] & 43 [40, 48] \\
\quad left out, farther from the outline & 17 & 11 [9, 13] & 10 [8, 12] & 11 [8, 13] \\
\quad added & 31 & 8 [1, 13] & 3 [$-$3, 9] & 5 [$-$1, 11] \\
\midrule
\multicolumn{5}{@{}l}{\emph{Unions}} \\
\quad holes, occluders and left out within 10 px of the outline & 52 & 82 [76, 88] & 80 [74, 87] & 81 [75, 87] \\
\quad everything left out & 69 & 93 [87, 99] & 91 [85, 98] & 92 [86, 99] \\
\midrule
\multicolumn{5}{@{}l}{\emph{Holes and occluders apart}} \\
\quad holes & 9 & 21 [16, 25] & 20 [15, 24] & 20 [16, 25] \\
\quad other categories' masks outside holes & 12 & 18 [14, 21] & 17 [14, 21] & 17 [14, 21] \\
\midrule
\multicolumn{5}{@{}l}{\emph{Other definitions of holes and occluders}} \\
\quad only in pairs with IoU of at least 0.5 & 17 & 33 [28, 38] & 32 [27, 37] & 32 [28, 37] \\
\quad only more than 10 px from the outline & 14 & 24 [19, 28] & 21 [17, 26] & 23 [18, 27] \\
\quad other categories from COCO's annotations only & 18 & 30 [25, 35] & 29 [24, 34] & 30 [25, 35] \\
\quad with occluders of the same category & 26 & 40 [34, 45] & 38 [33, 43] & 39 [34, 44] \\
\midrule
\multicolumn{5}{@{}l}{\emph{SAM-refined labels in place of COCO-ReM}} \\
\quad holes and occluders & 20 & 39 [33, 44] & 39 [33, 45] & 39 [33, 44] \\
\bottomrule
\end{tabular}
}
\caption{\textbf{Shares of COCO-ReM's shift by group of pixels.} \emph{Pixels}: share of all pixels on which matched instances differ. \emph{Edited COCO-ReM}: fall of the shift when LVIS's values are written into COCO-ReM. \emph{Edited LVIS}: rise of the shift when COCO-ReM's values are written into LVIS. Both are relative to COCO-ReM's shift of 4.50 AP. Brackets: 95\% image-bootstrap intervals, 2,000 resamples. Groups overlap across blocks. The last row uses the shift of the SAM-refined labels, 4.03 AP.}
\label{tab:cutouts}
\end{table}

\paragraph{Networks trained on different masks.}
\label{app:cutouts-trained}
For the networks in Section~\ref{sec:yardstick}, we use these edits to test whether the same pixels account for the surplus from training on refined masks under COCO-ReM. Let $D_r$ be the difference in mask AP under labels $r$ between the network trained on SAM-refined masks and its counterpart trained on polygons, in that order. We replace $s(L)$ in the formula above with the surplus $D_L-D_{\text{LVIS}}$. Under COCO-ReM this is 2.54 AP for Mask R-CNN and 3.25 for EoMT. The statistic and its interval were fixed before any trained network was scored under edited labels. Pixels left out by COCO-ReM account for 90\% of the surplus for Mask R-CNN and 117\% for EoMT (Table~\ref{tab:cutouts-trained}). The second share exceeds 100\% because the pixels added by COCO-ReM contribute slightly negatively to EoMT's surplus.

\begin{table}[!htbp]
\centering
{\footnotesize\setlength{\tabcolsep}{5pt}\begin{tabular}{@{}lcccc@{}}
\toprule
 & Share of & SAM's family, & \multicolumn{2}{c}{surplus on COCO-ReM of} \\
\cmidrule(l){4-5}
Pixels & pixels (\%) & shift & Mask R-CNN & EoMT \\
\midrule
everything left out & 69 & 92 [86, 99] & 90 [81, 101] & 117 [107, 130] \\
\quad holes and occluders & 22 & 38 [32, 42] & 42 [34, 49] & 55 [45, 63] \\
\quad within 10 px of the outline & 30 & 43 [40, 48] & 40 [34, 48] & 50 [44, 62] \\
\quad farther from the outline & 17 & 11 [8, 13] & 7 [5, 10] & 10 [6, 14] \\
added & 31 & 5 [$-$1, 11] & 10 [0, 20] & $-$13 [$-$24, $-$4] \\
\midrule
COCO-ReM as published (AP) & & +4.50 & +2.75 & +5.14 \\
left-out pixels restored (AP) & & +0.32 [0.03, 0.61] & +0.44 [$-$0.02, 0.88] & +1.43 [0.83, 1.90] \\
LVIS (AP) & & 0 & +0.21 & +1.89 \\
\bottomrule
\end{tabular}
}
\caption{\textbf{The same pixels account for the advantage of SAM's family and of networks trained on SAM-refined masks.} The upper block gives each pixel group's share (\%) of COCO-ReM's shift toward SAM's family and of the training surplus under COCO-ReM. The lower block gives the shift or gain in AP points under published COCO-ReM, COCO-ReM with the left-out pixels restored, and LVIS. Brackets: 95\% image-bootstrap intervals, 2,000 resamples; Mask R-CNN: means of two seeds; EoMT: one run per set of labels.}
\label{tab:cutouts-trained}
\end{table}

\begin{figure}[p]
\centering
\begin{minipage}[t]{0.49\textwidth}\centering
\includegraphics[width=\linewidth]{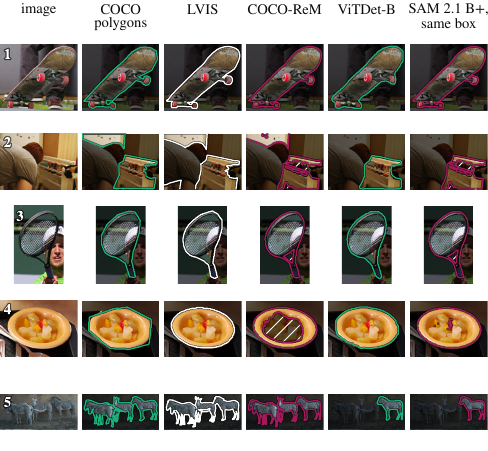}
\caption{Cells 1 to 5.}\label{fig:strip_col_1}
\end{minipage}\hfill
\begin{minipage}[t]{0.49\textwidth}\centering
\includegraphics[width=\linewidth]{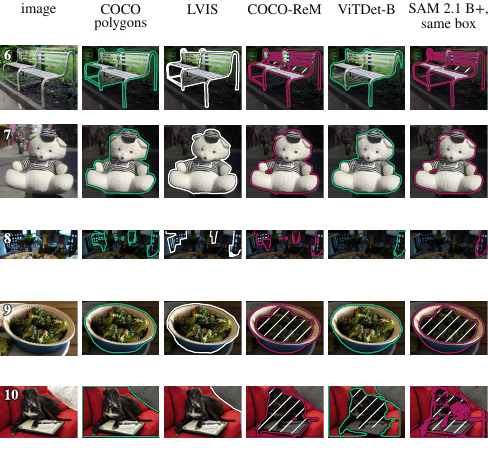}
\caption{Cells 6 to 10.}\label{fig:strip_col_2}
\end{minipage}\par\medskip
\begin{minipage}[t]{0.49\textwidth}\centering
\includegraphics[width=\linewidth]{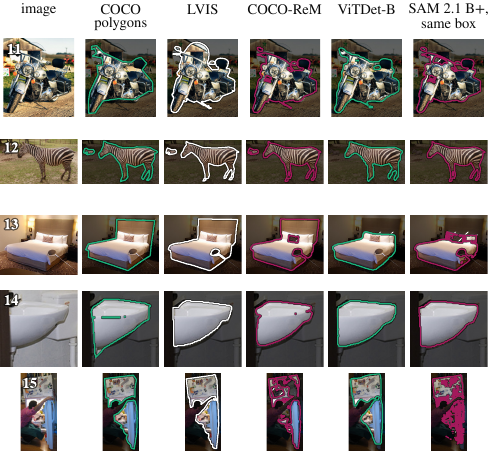}
\caption{Cells 11 to 15.}\label{fig:strip_col_3}
\end{minipage}\hfill
\begin{minipage}[t]{0.49\textwidth}\centering
\includegraphics[width=\linewidth]{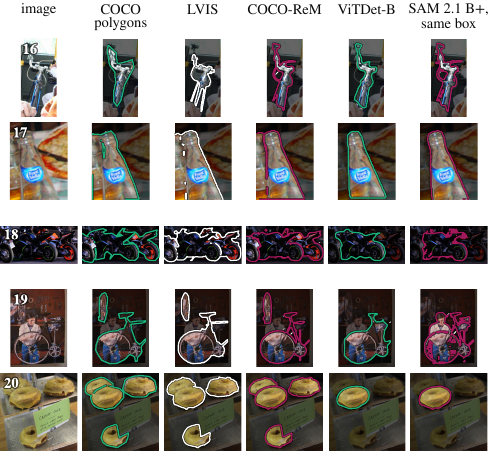}
\caption{Cells 16 to 20.}\label{fig:strip_col_4}
\end{minipage}
\par\smallskip{\small\raggedright \textbf{Figures~\ref{fig:strip_col_1} to~\ref{fig:strip_col_4}. All 20 randomly drawn cells.} The first 20 cells of a seeded draw over the 418 cells in which COCO-ReM leaves a
hole; Figure~\ref{fig:w7_crossed_closeup_key} shows cell 9 as a close-up, together with cells 6 and 2. Panels: the
image; the cell's mask under COCO's polygons, LVIS and COCO-ReM; and, on ViTDet-B's detection that best matches LVIS,
ViTDet-B's own mask and SAM 2.1 B+'s. Hatched: pixels of LVIS's mask that a mask leaves out inside its own outline or
under another category's annotation. The two models do not always differ: in cell 4 COCO-ReM cuts the food out of the
bowl and the model of SAM's family does not, in cell 10 the detector cuts the dog out too, and in cells 1, 7, 12 and 14
nothing visible differs. In cells 2, 3, 6, 9, 11 and 13 the detector is closer under LVIS and the model of SAM's family under
COCO-ReM; no cell changes the other way.\par}
\end{figure}

\paragraph{Examples.} Figures~\ref{fig:strip_col_1} to~\ref{fig:strip_col_4} show 20 cells drawn at random from those in which COCO-ReM leaves a hole. A 10 px band can cover much of an object. For the median LVIS instance, 75\% of the area lies within 10 px of the outline.

\section{Switching refinement tools}
\label{app:tools}

Section~\ref{sec:crossing} compares each refinement with COCO's polygons. Table~\ref{tab:crossing} compares the refinements directly by reporting the change in each gap from SegNext-refined to SAM-refined labels. With identical boxes, the gap of SAM's family over SegNext's increases by 8.49 AP.

\begin{table}[!htbp]
\centering
\small
\setlength{\tabcolsep}{3.5pt}
\begin{tabular}{@{}lrccc@{}}
\toprule
 & & \multicolumn{2}{c}{COCO val} & VOC 2012 \\
\cmidrule(lr){3-4}\cmidrule(l){5-5}
Gap & Pairs & SegNext-refined & mask-free SegNext & SegNext-refined \\
\midrule
SAM's family vs.\ detectors & 80 & +4.66 [4.40, 4.95] & +3.03 [2.67, 3.39] & +4.75 [4.09, 5.28] \\
SegNext's family vs.\ detectors & 16 & $-$3.82 [$-$4.04, $-$3.56] & $-$4.51 [$-$4.78, $-$4.24] & $-$0.44 [$-$0.64, $-$0.25] \\
SAM's vs.\ SegNext's, same boxes & 10 & +8.49 [8.15, 8.82] & +7.54 [7.15, 7.95] & +5.20 [4.48, 5.81] \\
SAM's family, same detections & 10 & +3.94 [3.70, 4.18] & -- & -- \\
\bottomrule
\end{tabular}
\caption{\textbf{From SegNext-refined to SAM-refined labels.} Mean change in each gap (AP points per pair, first family minus second). We use official mask AP on COCO val and COCO-style mask AP on the 2,913 images in the VOC 2012 segmentation train and val sets. Brackets: 98.3\% ($1 - 0.05/3$) bootstrap intervals in the first three rows, 95\% in the last.}
\label{tab:crossing}
\end{table}

The changes in the first three rows retain their signs when SegNext's mask channel starts empty (mask-free SegNext, with clicks still determined by the polygon, as are SAM's points). All four changes retain their signs under boundary AP~\cite{cheng2021-boundaryiou}. The first three are +8.15, $-$3.55 and +11.70, and the change on identical detections is +7.13. The change in the gap between SegNext's family and the detectors varies by detector. It ranges from $-$2.69 to $-$7.23 AP for six detectors and is close to zero for the two YOLO11 models ($-$0.14 and +0.03).

\paragraph{Three relatives of SegNext.}
\label{app:relatives}
SimpleClick ViT-B~\cite{liu2023-simpleclick} and RITM HRNet-32 and HRNet-18~\cite{sofiiuk2022-ritm} are click-based segmenters trained on COCO's polygons and LVIS's training masks, as is SegNext. They use the code base on which SegNext is built and were not initialized from SegNext; SimpleClick and SegNext both start from ViT-B weights pretrained as a masked autoencoder. Each refines the stored detections of Mask R-CNN and ViTDet-B, with
the detector's mask in its mask channel and the clicks used for SegNext's family. For identical detections, we measure the gap between each segmenter and the detector that supplied its input. We report the change in this gap from SegNext-refined to SAM-refined labels (official mask AP on COCO val, mean over the two box sources). The networks, the statistic and the decision rule (an interval that excludes zero) were fixed before any of their masks was scored. When we switch from SegNext-refined to SAM-refined labels, all three gaps shift toward the detector, by $-$1.95 [$-$2.07, $-$1.82], $-$3.12 [$-$3.27, $-$2.98] and $-$3.43 [$-$3.60, $-$3.29] AP, respectively. The corresponding change for the separately trained SegNext is $-$4.55 AP. These changes are relative to the detector. With ViTDet-B's boxes, SimpleClick itself scores 1.08 AP higher under SAM-refined labels, while ViTDet-B scores 4.00 AP higher.

\paragraph{PASCAL VOC 2012.} We fixed the quantities, the intervals and the same decision rule before refining any VOC masks or generating any model predictions on VOC images. We refine the original masks for the 2,913 images~\cite{everingham2012-voc} with both tools as on COCO. We use the COCO-trained weights and map VOC's 20 classes to COCO classes by name. We treat pixels marked as void by VOC as void for every set of labels and every model. We discard a predicted mask if more than half its area lies in void regions. All three changes are significant in the predicted direction (Table~\ref{tab:crossing}).

SBD~\cite{hariharan2011-sbd} annotates 2,237 of these images independently, as LVIS does for COCO. Relative to SBD, the gap of SAM's family over the detectors changes by +7.37 [6.53, 8.21] AP under SAM-refined labels, +2.75 [2.27, 3.22] under VOC's own masks and +2.85 [2.38, 3.33] under SegNext-refined labels. Here refinement with SAM does not improve agreement:
the SAM-refined labels differ from SBD on 10.9\% of the two masks' union, VOC's own on 10.1\%. SBD's outlines are coarser than VOC's, so our evidence on agreement rests on COCO and LVIS.

\section{Held-out networks}
\label{app:heldout}

Before computing mask AP for any of the eight networks, we recorded the networks, their origins (Table~\ref{tab:S-B2}), the predicted directions and the tests below. We added the later count after computing the point estimates.

\paragraph{The pre-specified mask AP test.} The test uses 128 pairs formed by comparing the eight networks, each with two box sources, against the eight detectors. We score the networks' masks with COCO mask AP on all val images for the COCO labels and with LVIS federated AP on 78 categories for LVIS. We consider rankings that are significant in opposite directions under a given set of labels and LVIS. At least 80\% must favor the model predicted from its origin: the detector under COCO's polygons and Sama-COCO, and the SAM-derived network under COCO-ReM and the SAM-refined labels. The predictions were correct in 20 of 20, 17 of 17, 15 of 15 and 12 of 12 cases, respectively. Together these give 64 of 64 cases across 37 distinct pairs covering all networks. A later count with one evaluator on the COCO--LVIS subset gives 73 of 73.

\paragraph{Stricter tests of pixel loss.} Three further tests look at single pixels. For a set of pixels, let $\delta$ be the share on which a network's masks equal the SAM-refined labels, minus the same share for the detector whose boxes it uses. A test passes if the specified quantity is significant for each of the eight networks using ViTDet-B's boxes, with simultaneous intervals across networks. None of the three tests meets all its criteria, and no result is in the direction opposite to its prediction (Table~\ref{tab:pixel-tests}). On pixels removed by SAM but retained by LVIS and SegNext, all eight networks agree with SAM significantly more often than their detector does. On added pixels, two networks do. The stronger result for removed pixels is consistent with the role of left-out pixels in Section~\ref{sec:mechanism}.

\begin{table}[!htbp]
\centering\footnotesize\setlength{\tabcolsep}{4pt}
\begin{tabular}{@{}>{\raggedright\arraybackslash}p{0.15\linewidth}>{\raggedright\arraybackslash}p{0.33\linewidth}>{\raggedright\arraybackslash}p{0.29\linewidth}>{\raggedright\arraybackslash}p{0.15\linewidth}@{}}
\toprule
Test & Pixels & Quantity & Significant \\
\midrule
Margin & SAM-refined and SegNext-refined labels differ (COCO val) & $\delta$ minus half of SAM ViT-H's $\delta$ & 7 of 8 \\
Removed and added & only the SAM-refined labels depart from LVIS, by removing or by adding the pixel (COCO--LVIS subset) & $\delta$ & removed 8 of 8, added 2 of 8 \\
Beyond a change of size & the same & $\delta$ minus its value for the detector's mask resized to the network's area & removed 8 of 8, added 7 of 8 \\
\bottomrule
\end{tabular}
\caption{\textbf{Three stricter tests on the held-out networks.} SAM-HQ ViT-B falls short of the first criterion at 0.023 [$-$0.0003, 0.045] and of the last criterion on added pixels at 0.098 [$-$0.005, 0.217].}
\label{tab:pixel-tests}
\end{table}

\begin{figure}[!htbp]
\centering
\begin{minipage}[c]{0.55\linewidth}
\includegraphics[width=\linewidth]{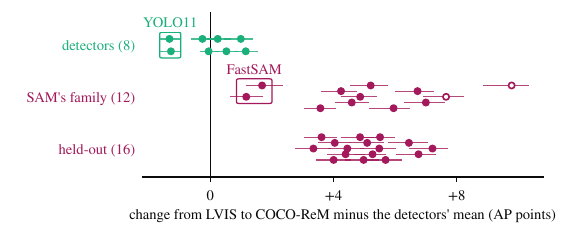}
\end{minipage}\hfill
\begin{minipage}[c]{0.42\linewidth}
\caption{\textbf{SAM-derived models gain most.} Each model's change in mask AP from LVIS to COCO-ReM on the COCO--LVIS subset, minus the detectors' mean change, with 95\% intervals. The hollow marker denotes SAM ViT-H. Boxes highlight FastSAM, a YOLOv8 segmenter trained on masks drawn by SAM, and the COCO-trained YOLO11 models.}
\label{fig:w6_lineage_dots_arrows}
\end{minipage}
\end{figure}

\paragraph{All models.} Figure~\ref{fig:w6_lineage_dots_arrows} compares each held-out network's change from LVIS to COCO-ReM with those of the other models.

\paragraph{SAM 3.} We recorded SAM~3~\cite{carion2025-sam3} (used under the SAM License) as an additional held-out network before generating any of its outputs. SAM~3 shares no weights with SAM ViT-H. The two are related through the use of SA-1B in training and the design of the task. With detections held fixed, switching from SegNext-refined to SAM-refined labels increases its gap over the detector by 4.56 [4.21, 4.87] AP using ViTDet-B's boxes and by 5.97 [5.71, 6.24] using Mask R-CNN's boxes.

\section{Training experiments}
\label{app:swap}

\subsection{Mask R-CNN}
\paragraph{Protocol.} We train torchvision's \texttt{maskrcnn\_resnet50\_fpn\_v2}~\cite{he2017-maskrcnn} with an ImageNet-1K backbone and no COCO-trained weights on the 117,266 usable images of COCO train2017. We train for 12 epochs with batch size 16 and fp16, using SGD with learning rate 0.02, momentum 0.9 and weight decay $10^{-4}$. After a linear warm-up over 1,000 iterations, the rate is divided by 10 at epochs 8 and 11. We train one network on COCO's polygons and the other on masks of the same instances refined with COCO-ReM's released refiner. For the 22 empty refinements, we retain COCO's mask. Boxes, classes and crowd regions are COCO's in both cases, so only the masks differ. The seed fixes initialization and image order. We train a third network on Sama-COCO's released training annotations, including its instances, classes and crowd flags.

\paragraph{Tests.} We specified the first test before training. Let $d$ be a network's mask AP on COCO val under SAM-refined labels minus its mask AP under SegNext-refined labels. We predicted that $d$ would be at least 1 AP larger for the network trained on refined masks. The difference is $+2.77$ $[+2.57,+2.95]$, with $+2.72$ and $+2.82$ on the two seeds. Before computing any scores, we specified a second test. We define the \emph{surplus} as the gain over the network trained on polygons under labels of the kind used for training, minus the corresponding gain under LVIS. We predicted a positive surplus. It is $+2.41$ $[+2.01,+2.81]$ for the network trained on SAM-refined masks, scored on SAM-refined labels, and $+1.53$ $[+1.15,+1.90]$ for the one trained on Sama-COCO. On LVIS alone, neither network differs significantly from the one trained on polygons. The estimates are $+0.21$ $[-0.25,+0.67]$ and $-0.37$ $[-0.84,+0.12]$, respectively (Table~\ref{tab:swap-ap}). For the network trained on SAM-refined masks, the two seeds give $+0.56$ and $-0.14$. For this network, the surplus under COCO-ReM is $+2.54$ $[+2.15,+2.92]$. The gain under LVIS minus half the gain under COCO-ReM is $-1.16$ $[-1.52,-0.80]$.

\begin{table}[!htbp]
\centering\footnotesize\setlength{\tabcolsep}{3pt}
\begin{tabular}{@{}lcccccccc@{}}
\toprule
 & \multicolumn{3}{c}{COCO val2017} & \multicolumn{5}{c}{COCO--LVIS subset} \\
\cmidrule(lr){2-4}\cmidrule(l){5-9}
labels & polygon & SAM & Sama & polygon & SAM & Sama & SAM $-$ polygon [95\%] & Sama $-$ polygon [95\%] \\
\midrule
COCO polygons   & 35.09 & 33.55 & 33.25 & 47.88 & 45.90 & 46.05 & $-$1.97 [$-$2.44, $-$1.54] & $-$1.83 [$-$2.30, $-$1.34] \\
Sama-COCO       & 35.05 & 34.30 & 37.07 & 49.59 & 48.47 & 50.74 & $-$1.12 [$-$1.51, $-$0.68] & $+$1.16 [$+$0.66, $+$1.67] \\
SegNext-refined & 37.66 & 36.69 & 35.44 & 51.36 & 49.93 & 48.97 & $-$1.42 [$-$1.90, $-$0.94] & $-$2.39 [$-$2.88, $-$1.84] \\
SAM-refined       & 38.15 & 39.94 & 36.94 & 51.24 & 53.86 & 50.50 & $+$2.62 [$+$2.15, $+$3.00] & $-$0.74 [$-$1.24, $-$0.25] \\
COCO-ReM        & 36.83 & 38.70 & 37.04 & 51.79 & 54.54 & 51.27 & $+$2.75 [$+$2.30, $+$3.14] & $-$0.52 [$-$1.02, $-$0.01] \\
LVIS            & --    & --    & --    & 49.27 & 49.48 & 48.91 & $+$0.21 [$-$0.25, $+$0.67] & $-$0.37 [$-$0.84, $+$0.12] \\
\bottomrule
\end{tabular}
\caption{\textbf{Each detector scores best, relative to LVIS, on labels like those it was trained on.} Mean mask AP over two seeds for Mask R-CNN trained on COCO's polygons, SAM-refined masks or Sama-COCO. We use official mask AP on COCO val2017 (LVIS not scored there) and a common evaluator on the COCO--LVIS subset. Differences are computed before rounding;
brackets: 95\% intervals from 2,000 image resamples.}
\label{tab:swap-ap}
\end{table}

\subsection{EoMT and boundary AP}
\label{app:swap-eomt}
\label{app:swap-boundary}
We trained EoMT~\cite{kerssies2025-eomt} once on each of the two sets of labels using the authors' code and settings for COCO instance segmentation. We used ViT-L initialized with DINOv2 weights~\cite{oquab2023-dinov2}, $640\times640$ images, 200 queries and 12 epochs with batch size 16. Images, instances, boxes and classes are those of the Mask R-CNN experiment, and the two runs share initialization, image order
and crops. We fixed the contrasts before computing mask AP for either network under any labels other than COCO's polygons.

The network trained on refined masks gains $+5.14$ under COCO-ReM and $+1.89$ under LVIS (Table~\ref{tab:swap-eomt}), a surplus of $+3.25$ $[+2.61,+3.71]$; the gain under LVIS minus half the gain under COCO-ReM is $-0.68$ $[-1.15,-0.20]$. For boundary AP~\cite{cheng2021-boundaryiou} (dilation 0.02 of the image diagonal), both networks improve under LVIS, again by less than half their gain under COCO-ReM: the gain under LVIS minus half of that gain is $-0.88$ $[-1.22,-0.48]$ for Mask R-CNN and $-2.54$ $[-3.01,-1.97]$ for EoMT.

\begin{table}[!htbp]
\centering\footnotesize\setlength{\tabcolsep}{4pt}
\begin{tabular}{@{}lccccc@{}}
\toprule
 & \multicolumn{3}{c}{EoMT, mask AP} & \multicolumn{2}{c}{Boundary AP, SAM $-$ polygon [95\%]} \\
\cmidrule(lr){2-4}\cmidrule(l){5-6}
labels & polygon & SAM & SAM $-$ polygon [95\%] & Mask R-CNN, two seeds & EoMT, one run \\
\midrule
COCO polygons   & 58.55 & 56.60 & $-$1.95 [$-$2.63, $-$1.51] & $-$0.63 [$-$0.97, $-$0.27] & $-$2.49 [$-$3.01, $-$2.00] \\
Sama-COCO       & 60.36 & 60.01 & $-$0.36 [$-$1.08, $+$0.09] & $+$0.04 [$-$0.31, $+$0.44] & $-$0.67 [$-$1.30, $-$0.17] \\
SegNext-refined & 65.49 & 63.87 & $-$1.62 [$-$2.38, $-$1.13] & $-$0.07 [$-$0.44, $+$0.34] & $-$2.74 [$-$3.37, $-$2.19] \\
SAM-refined       & 63.66 & 68.77 & $+$5.11 [$+$4.38, $+$5.51] & $+$5.10 [$+$4.71, $+$5.45] & $+$10.77 [$+$9.97, $+$11.22] \\
COCO-ReM        & 64.64 & 69.78 & $+$5.14 [$+$4.41, $+$5.54] & $+$5.41 [$+$5.03, $+$5.75] & $+$11.08 [$+$10.23, $+$11.55] \\
LVIS            & 62.14 & 64.03 & $+$1.89 [$+$1.24, $+$2.37] & $+$1.82 [$+$1.42, $+$2.27] & $+$3.00 [$+$2.41, $+$3.52] \\
\bottomrule
\end{tabular}
\caption{\textbf{Mask AP for EoMT and boundary AP for both pairs of networks.} Results on the COCO--LVIS subset. Columns polygon and SAM: training on COCO's polygons and on SAM-refined masks. Conventions as in Table~\ref{tab:swap-ap}.}
\label{tab:swap-eomt}
\end{table}

\subsection{COCONut's released checkpoints}
\label{app:coconut}
COCONut's authors released kMaX-DeepLab checkpoints trained on COCO and COCONut-S~\cite{deng2024-coconut}. To produce COCONut-S, annotators relabeled COCO's training images by editing COCO and Sama-COCO masks with machine proposals, which changes instances as well as masks. Models, evaluation and prediction were
fixed before we scored any of them. We reproduce the published AP for the ResNet-50 pair. For the ConvNeXt-L model trained on COCO we obtain 43.98 under COCO's polygons compared with the published 45.0, so we exclude that pair. We evaluate the ResNet-50 pair on Sama-COCO in place of COCONut's own validation labels. On all of COCO val, the two scores under Sama-COCO, 40.65 and 44.43, agree to within 0.05 with those that the authors report under their own labels.

On the COCO--LVIS subset the model trained on COCONut-S trails the one trained on COCO by 1.66 AP under COCO's polygons, leads by 1.93 $[0.92,2.86]$ under Sama-COCO, and trails by 0.16 $[-1.11,0.80]$ under LVIS. Its surplus is $+2.09$ $[+1.48,+2.62]$, positive as predicted.

\subsection{Rankings among 16 detectors}
\label{app:swap-panel}
We score 16 detectors on the COCO--LVIS subset: the eight of Section~\ref{sec:setup}, Cascade ViTDet-L~\cite{li2022-vitdet}, COCONut's two ResNet-50 models, Mask R-CNN trained on COCO's polygons, on SAM-refined masks and on Sama-COCO (mean AP of two seeds), and the two EoMT networks. None of the 120 pairs is ranked significantly in opposite directions by COCO-ReM and LVIS.
Of the 108 pairs with significant gaps under LVIS, four have the opposite sign under COCO-ReM, with nonsignificant gaps of 0.02 to 0.44 AP. The sizes of the gaps differ more: seven gaps of at least 1 AP are significant under COCO-ReM only, and three that are significant under both are less than half as large under LVIS.


{\small
\begin{thebibliography}{46}
\providecommand{\natexlab}[1]{#1}
\providecommand{\url}[1]{\texttt{#1}}
\expandafter\ifx\csname urlstyle\endcsname\relax
  \providecommand{\doi}[1]{doi: #1}\else
  \providecommand{\doi}{doi: \begingroup \urlstyle{rm}\Url}\fi

\bibitem[Awuni et~al.(2026)Awuni, Achenie, Partey, Owusu, and
  Sowah]{awuni2026-who}
David~Ababio Awuni, Luke E.~K. Achenie, Benjamin~Tei Partey, Elvis~Gyasi Owusu,
  and Nii-Nai~Derrick Sowah.
\newblock {Who Judges Matters: Measuring Family-Conditioned Preference in
  LLM-as-Judge Panels}.
\newblock \emph{arXiv preprint arXiv:2609.17857}, 2026.

\bibitem[Berzak et~al.(2016)Berzak, Huang, Barbu, Korhonen, and
  Katz]{berzak2016-anchoring}
Yevgeni Berzak, Yan Huang, Andrei Barbu, Anna Korhonen, and Boris Katz.
\newblock {Anchoring and Agreement in Syntactic Annotations}.
\newblock In \emph{Proceedings of the 2016 Conference on Empirical Methods in
  Natural Language Processing (EMNLP)}, pages 2215--2224. Association for
  Computational Linguistics, 2016.

\bibitem[Beyer et~al.(2020)Beyer, H{\'{e}}naff, Kolesnikov, Zhai, and van~den
  Oord]{beyer2020-we}
Lucas Beyer, Olivier~J. H{\'{e}}naff, Alexander Kolesnikov, Xiaohua Zhai, and
  A{\"{a}}ron van~den Oord.
\newblock {Are we done with ImageNet?}
\newblock \emph{arXiv preprint arXiv:2006.07159}, 2020.

\bibitem[Carion et~al.(2026)Carion, Gustafson, Hu, Debnath, Hu, Suris, Ryali,
  Alwala, Khedr, Huang, Lei, Ma, Guo, Kalla, Marks, Greer, Wang, Sun,
  R{\"{a}}dle, Afouras, Mavroudi, Xu, Wu, Zhou, Momeni, Hazra, Ding, Vaze,
  Porcher, Li, Li, Kamath, Cheng, Doll{\'{a}}r, Ravi, Saenko, Zhang, and
  Feichtenhofer]{carion2025-sam3}
Nicolas Carion, Laura Gustafson, Yuan-Ting Hu, Shoubhik Debnath, Ronghang Hu,
  Didac Suris, Chaitanya Ryali, Kalyan~Vasudev Alwala, Haitham Khedr, Andrew
  Huang, Jie Lei, Tengyu Ma, Baishan Guo, Arpit Kalla, Markus Marks, Joseph
  Greer, Meng Wang, Peize Sun, Roman R{\"{a}}dle, Triantafyllos Afouras,
  Effrosyni Mavroudi, Katherine Xu, Tsung-Han Wu, Yu Zhou, Liliane Momeni,
  Rishi Hazra, Shuangrui Ding, Sagar Vaze, Francois Porcher, Feng Li, Siyuan
  Li, Aishwarya Kamath, Ho~Kei Cheng, Piotr Doll{\'{a}}r, Nikhila Ravi, Kate
  Saenko, Pengchuan Zhang, and Christoph Feichtenhofer.
\newblock {SAM 3: Segment Anything with Concepts}.
\newblock In \emph{The Fourteenth International Conference on Learning
  Representations (ICLR)}, 2026.

\bibitem[Chen et~al.(2024{\natexlab{a}})Chen, Fang, Ma, and
  Wang]{chen2023-slimsam}
Zigeng Chen, Gongfan Fang, Xinyin Ma, and Xinchao Wang.
\newblock {SlimSAM: 0.1\% Data Makes Segment Anything Slim}.
\newblock In \emph{Advances in Neural Information Processing Systems 37
  (NeurIPS 2024)}, pages 39434--39461, 2024{\natexlab{a}}.

\bibitem[Chen et~al.(2024{\natexlab{b}})Chen, Wang, Cao, Liu, Gao, Cui, Zhu,
  Ye, et~al.]{chen2024-expanding}
Zhe Chen, Weiyun Wang, Yue Cao, Yangzhou Liu, Zhangwei Gao, Erfei Cui, Jinguo
  Zhu, Shenglong Ye, et~al.
\newblock {Expanding Performance Boundaries of Open-Source Multimodal Models
  with Model, Data, and Test-Time Scaling}.
\newblock \emph{arXiv preprint arXiv:2412.05271}, 2024{\natexlab{b}}.

\bibitem[Cheng et~al.(2021)Cheng, Girshick, Doll{\'{a}}r, Berg, and
  Kirillov]{cheng2021-boundaryiou}
Bowen Cheng, Ross Girshick, Piotr Doll{\'{a}}r, Alexander~C. Berg, and
  Alexander Kirillov.
\newblock {Boundary {IoU}: Improving Object-Centric Image Segmentation
  Evaluation}.
\newblock In \emph{Proceedings of the IEEE/CVF Conference on Computer Vision
  and Pattern Recognition (CVPR)}, pages 15334--15342, 2021.

\bibitem[Cheng et~al.(2022)Cheng, Misra, Schwing, Kirillov, and
  Girdhar]{cheng2022-mask2former}
Bowen Cheng, Ishan Misra, Alexander~G. Schwing, Alexander Kirillov, and Rohit
  Girdhar.
\newblock {Masked-attention Mask Transformer for Universal Image Segmentation}.
\newblock In \emph{Proceedings of the IEEE/CVF Conference on Computer Vision
  and Pattern Recognition (CVPR)}, pages 1280--1289, 2022.

\bibitem[Cheng et~al.(2020)Cheng, Chung, Tai, and Tang]{cheng2020-cascadepsp}
Ho~Kei Cheng, Jihoon Chung, Yu-Wing Tai, and Chi-Keung Tang.
\newblock {CascadePSP: Toward Class-Agnostic and Very High-Resolution
  Segmentation via Global and Local Refinement}.
\newblock In \emph{Proceedings of the IEEE/CVF Conference on Computer Vision
  and Pattern Recognition (CVPR)}, pages 8887--8896, 2020.

\bibitem[Deng et~al.(2024)Deng, Yu, Wang, Shen, and Chen]{deng2024-coconut}
Xueqing Deng, Qihang Yu, Peng Wang, Xiaohui Shen, and Liang-Chieh Chen.
\newblock {COCONut: Modernizing COCO Segmentation}.
\newblock In \emph{Proceedings of the IEEE/CVF Conference on Computer Vision
  and Pattern Recognition (CVPR)}, pages 21863--21873, 2024.

\bibitem[Everingham et~al.(2012)Everingham, {Van Gool}, Williams, Winn, and
  Zisserman]{everingham2012-voc}
Mark Everingham, Luc {Van Gool}, Christopher K.~I. Williams, John Winn, and
  Andrew Zisserman.
\newblock {The {PASCAL} Visual Object Classes Challenge 2012 ({VOC2012})
  Results}, 2012.

\bibitem[Freitag et~al.(2020)Freitag, Grangier, and Caswell]{freitag2020-bleu}
Markus Freitag, David Grangier, and Isaac Caswell.
\newblock {BLEU might be Guilty but References are not Innocent}.
\newblock In \emph{Proceedings of the 2020 Conference on Empirical Methods in
  Natural Language Processing (EMNLP)}, pages 61--71. Association for
  Computational Linguistics, 2020.

\bibitem[Gupta et~al.(2019)Gupta, Doll{\'{a}}r, and Girshick]{gupta2019-lvis}
Agrim Gupta, Piotr Doll{\'{a}}r, and Ross Girshick.
\newblock {LVIS: A Dataset for Large Vocabulary Instance Segmentation}.
\newblock In \emph{Proceedings of the IEEE/CVF Conference on Computer Vision
  and Pattern Recognition (CVPR)}, pages 5351--5359, 2019.

\bibitem[Hariharan et~al.(2011)Hariharan, Arbel{\'a}ez, Bourdev, Maji, and
  Malik]{hariharan2011-sbd}
Bharath Hariharan, Pablo Arbel{\'a}ez, Lubomir Bourdev, Subhransu Maji, and
  Jitendra Malik.
\newblock {Semantic Contours from Inverse Detectors}.
\newblock In \emph{Proceedings of the International Conference on Computer
  Vision (ICCV)}, pages 991--998, 2011.

\bibitem[He et~al.(2017)He, Gkioxari, Doll{\'{a}}r, and
  Girshick]{he2017-maskrcnn}
Kaiming He, Georgia Gkioxari, Piotr Doll{\'{a}}r, and Ross Girshick.
\newblock {Mask R-CNN}.
\newblock In \emph{Proceedings of the IEEE International Conference on Computer
  Vision (ICCV)}, pages 2980--2988, 2017.

\bibitem[Jocher and Qiu(2024)]{jocher2024-yolo11}
Glenn Jocher and Jing Qiu.
\newblock {Ultralytics {YOLO11}}, 2024.
\newblock Software, version 11.0.0.

\bibitem[Ke et~al.(2023)Ke, Ye, Danelljan, Liu, Tai, Tang, and
  Yu]{ke2023-samhq}
Lei Ke, Mingqiao Ye, Martin Danelljan, Yifan Liu, Yu-Wing Tai, Chi-Keung Tang,
  and Fisher Yu.
\newblock {Segment Anything in High Quality}.
\newblock In \emph{Advances in Neural Information Processing Systems 36
  (NeurIPS 2023)}, pages 29914--29934, 2023.

\bibitem[Kerssies et~al.(2025)Kerssies, Cavagnero, Hermans, Norouzi, Averta,
  Leibe, Dubbelman, and {de Geus}]{kerssies2025-eomt}
Tommie Kerssies, Niccol{\`o} Cavagnero, Alexander Hermans, Narges Norouzi,
  Giuseppe Averta, Bastian Leibe, Gijs Dubbelman, and Daan {de Geus}.
\newblock {Your ViT is Secretly an Image Segmentation Model}.
\newblock In \emph{Proceedings of the IEEE/CVF Conference on Computer Vision
  and Pattern Recognition (CVPR)}, pages 25303--25313, 2025.

\bibitem[Kimhi et~al.(2026)Kimhi, Rivlin, and Baskin]{kimhi2024-noisy}
Moshe Kimhi, Ehud Rivlin, and Chaim Baskin.
\newblock {Sfumato Supervision: Learning Instance Segmentation with Noisy
  Labels}.
\newblock \emph{arXiv preprint arXiv:2406.10891v4}, 2026.

\bibitem[Kirillov et~al.(2023)Kirillov, Mintun, Ravi, Mao, Rolland, Gustafson,
  Xiao, Whitehead, Berg, Lo, Doll{\'{a}}r, and Girshick]{kirillov2023-segment}
Alexander Kirillov, Eric Mintun, Nikhila Ravi, Hanzi Mao, Chloe Rolland, Laura
  Gustafson, Tete Xiao, Spencer Whitehead, Alexander~C. Berg, Wan-Yen Lo, Piotr
  Doll{\'{a}}r, and Ross Girshick.
\newblock {Segment Anything}.
\newblock In \emph{Proceedings of the IEEE/CVF International Conference on
  Computer Vision (ICCV)}, pages 3992--4003, 2023.
\newblock Section and figure numbers follow arXiv:2304.02643.

\bibitem[Li et~al.(2026)Li, Sun, Huang, Zhong, Jiang, Han, Zhang, Wang, and
  Liu]{li2025-preference}
Dawei Li, Renliang Sun, Yue Huang, Ming Zhong, Bohan Jiang, Jiawei Han,
  Xiangliang Zhang, Wei Wang, and Huan Liu.
\newblock {Preference Leakage: A Contamination Problem in LLM-as-a-judge}.
\newblock In \emph{The Fourteenth International Conference on Learning
  Representations (ICLR)}, 2026.

\bibitem[Li et~al.(2022)Li, Mao, Girshick, and He]{li2022-vitdet}
Yanghao Li, Hanzi Mao, Ross Girshick, and Kaiming He.
\newblock {Exploring Plain Vision Transformer Backbones for Object Detection}.
\newblock In \emph{European Conference on Computer Vision (ECCV)}, pages
  280--296. Springer, 2022.

\bibitem[Lin et~al.(2014)Lin, Maire, Belongie, Hays, Perona, Ramanan,
  Doll{\'{a}}r, and Zitnick]{lin2014-coco}
Tsung-Yi Lin, Michael Maire, Serge Belongie, James Hays, Pietro Perona, Deva
  Ramanan, Piotr Doll{\'{a}}r, and C.~Lawrence Zitnick.
\newblock {Microsoft COCO: Common Objects in Context}.
\newblock In \emph{European Conference on Computer Vision (ECCV)}, pages
  740--755. Springer, 2014.

\bibitem[Lin et~al.(2025)Lin, Li, Shao, Yang, Zhao, He, Luo, and
  Zhang]{lin2025-samrefiner}
Yuqi Lin, Hengjia Li, Wenqi Shao, Zheng Yang, Jun Zhao, Xiaofei He, Ping Luo,
  and Kaipeng Zhang.
\newblock {SAMRefiner: Taming Segment Anything Model for Universal Mask
  Refinement}.
\newblock In \emph{The Thirteenth International Conference on Learning
  Representations (ICLR)}, 2025.

\bibitem[Liu et~al.(2023)Liu, Xu, Bertasius, and
  Niethammer]{liu2023-simpleclick}
Qin Liu, Zhenlin Xu, Gedas Bertasius, and Marc Niethammer.
\newblock {SimpleClick: Interactive Image Segmentation with Simple Vision
  Transformers}.
\newblock In \emph{Proceedings of the IEEE/CVF International Conference on
  Computer Vision (ICCV)}, pages 22233--22243, 2023.

\bibitem[Liu et~al.(2024)Liu, Cho, Bansal, and Niethammer]{liu2024-segnext}
Qin Liu, Jaemin Cho, Mohit Bansal, and Marc Niethammer.
\newblock {Rethinking Interactive Image Segmentation with Low Latency, High
  Quality, and Diverse Prompts}.
\newblock In \emph{Proceedings of the IEEE/CVF Conference on Computer Vision
  and Pattern Recognition (CVPR)}, pages 3773--3782, 2024.

\bibitem[Megli{\v{c}} et~al.(2023)Megli{\v{c}}, Sunoqrot, Bathen, and
  Elschot]{meglic2023-labelset}
Jakob Megli{\v{c}}, Mohammed R.~S. Sunoqrot, Tone~Frost Bathen, and Mattijs
  Elschot.
\newblock {Label-set impact on deep learning-based prostate segmentation on
  MRI}.
\newblock \emph{Insights into Imaging}, 14:\penalty0 157, 2023.

\bibitem[Northcutt et~al.(2021)Northcutt, Athalye, and
  Mueller]{northcutt2021-pervasive}
Curtis~G. Northcutt, Anish Athalye, and Jonas Mueller.
\newblock {Pervasive Label Errors in Test Sets Destabilize Machine Learning
  Benchmarks}.
\newblock In \emph{Proceedings of the Neural Information Processing Systems
  Track on Datasets and Benchmarks}, 2021.

\bibitem[Oquab et~al.(2024)Oquab, Darcet, Moutakanni, Vo, Szafraniec, Khalidov,
  Fernandez, Haziza, et~al.]{oquab2023-dinov2}
Maxime Oquab, Timoth{\'e}e Darcet, Th{\'e}o Moutakanni, Huy~V. Vo, Marc
  Szafraniec, Vasil Khalidov, Pierre Fernandez, Daniel Haziza, et~al.
\newblock {DINOv2: Learning Robust Visual Features without Supervision}.
\newblock \emph{Transactions on Machine Learning Research}, 2024.

\bibitem[Panickssery et~al.(2024)Panickssery, Bowman, and
  Feng]{panickssery2024-llm}
Arjun Panickssery, Samuel~R. Bowman, and Shi Feng.
\newblock {LLM Evaluators Recognize and Favor Their Own Generations}.
\newblock In \emph{Advances in Neural Information Processing Systems 37
  (NeurIPS 2024)}, pages 68772--68802, 2024.

\bibitem[Penquitt et~al.(2026)Penquitt, Klees, van Betteray, Jashnieh, Stehr,
  Rottmann, and Schmarje]{penquitt2026-object}
Sarina Penquitt, Jonathan Klees, Antonia van Betteray, Parssa Jashnieh, Peter
  Stehr, Matthias Rottmann, and Lars Schmarje.
\newblock {Object Detection Benchmarks are Incomplete: The Role of Label Errors
  and Annotation Uncertainty}.
\newblock \emph{arXiv preprint arXiv:2609.21822}, 2026.

\bibitem[Popovi{\'{c}} et~al.(2016)Popovi{\'{c}}, Ar{\v{c}}an, and
  Lommel]{popovic2016-postedits}
Maja Popovi{\'{c}}, Mihael Ar{\v{c}}an, and Arle Lommel.
\newblock {Potential and Limits of Using Post-edits as Reference Translations
  for MT Evaluation}.
\newblock In \emph{Proceedings of the 19th Annual Conference of the European
  Association for Machine Translation (EAMT)}, pages 218--229, 2016.

\bibitem[Ravi et~al.(2025)Ravi, Gabeur, Hu, Hu, Ryali, Ma, Khedr, R{\"{a}}dle,
  Rolland, Gustafson, Mintun, Pan, Alwala, Carion, Wu, Girshick, Doll{\'{a}}r,
  and Feichtenhofer]{ravi2024-sam2}
Nikhila Ravi, Valentin Gabeur, Yuan-Ting Hu, Ronghang Hu, Chaitanya Ryali,
  Tengyu Ma, Haitham Khedr, Roman R{\"{a}}dle, Chloe Rolland, Laura Gustafson,
  Eric Mintun, Junting Pan, Kalyan~Vasudev Alwala, Nicolas Carion, Chao-Yuan
  Wu, Ross Girshick, Piotr Doll{\'{a}}r, and Christoph Feichtenhofer.
\newblock {SAM 2: Segment Anything in Images and Videos}.
\newblock In \emph{The Thirteenth International Conference on Learning
  Representations (ICLR)}, 2025.

\bibitem[Schroeder et~al.(2025)Schroeder, Roy, and Kabbara]{schroeder2025-just}
Hope Schroeder, Deb Roy, and Jad Kabbara.
\newblock {Just Put a Human in the Loop? Investigating LLM-Assisted Annotation
  for Subjective Tasks}.
\newblock In \emph{Findings of the Association for Computational Linguistics:
  ACL 2025}, pages 25771--25795. Association for Computational Linguistics,
  2025.

\bibitem[Shankar et~al.(2020)Shankar, Roelofs, Mania, Fang, Recht, and
  Schmidt]{shankar2020-evaluating}
Vaishaal Shankar, Rebecca Roelofs, Horia Mania, Alex Fang, Benjamin Recht, and
  Ludwig Schmidt.
\newblock {Evaluating Machine Accuracy on {ImageNet}}.
\newblock In \emph{Proceedings of the International Conference on Machine
  Learning (ICML)}, pages 8634--8644, 2020.

\bibitem[Shu et~al.(2025)Shu, Li, Tang, Zhang, Chen, Li, Wang, and
  Chen]{shu2023-tinysam}
Han Shu, Wenshuo Li, Yehui Tang, Yiman Zhang, Yihao Chen, Houqiang Li, Yunhe
  Wang, and Xinghao Chen.
\newblock {TinySAM: Pushing the Envelope for Efficient Segment Anything Model}.
\newblock In \emph{Proceedings of the AAAI Conference on Artificial
  Intelligence}, pages 20470--20478, 2025.

\bibitem[Singh et~al.(2024)Singh, Yadav, Jain, Shi, Johnson, and
  Desai]{singh2024-cocorem}
Shweta Singh, Aayan Yadav, Jitesh Jain, Humphrey Shi, Justin Johnson, and Karan
  Desai.
\newblock {Benchmarking Object Detectors with COCO: A New Path Forward}.
\newblock In \emph{European Conference on Computer Vision (ECCV)}, pages
  279--295. Springer, 2024.

\bibitem[Sofiiuk et~al.(2022)Sofiiuk, Petrov, and Konushin]{sofiiuk2022-ritm}
Konstantin Sofiiuk, Ilya~A. Petrov, and Anton Konushin.
\newblock {Reviving Iterative Training with Mask Guidance for Interactive
  Segmentation}.
\newblock In \emph{Proceedings of the IEEE International Conference on Image
  Processing (ICIP)}, pages 3141--3145, 2022.

\bibitem[Vasudevan et~al.(2022)Vasudevan, Caine, Gontijo-Lopes, Fridovich-Keil,
  and Roelofs]{vasudevan2022-when}
Vijay Vasudevan, Benjamin Caine, Raphael Gontijo-Lopes, Sara Fridovich-Keil,
  and Rebecca Roelofs.
\newblock {When does dough become a bagel? Analyzing the remaining mistakes on
  ImageNet}.
\newblock In \emph{Advances in Neural Information Processing Systems 35
  (NeurIPS 2022)}, pages 6720--6734, 2022.

\bibitem[Wang et~al.(2023)Wang, Chen, Lin, Han, and Ding]{wang2023-repvitsam}
Ao Wang, Hui Chen, Zijia Lin, Jungong Han, and Guiguang Ding.
\newblock {RepViT-SAM: Towards Real-Time Segmenting Anything}.
\newblock \emph{arXiv preprint arXiv:2312.05760}, 2023.

\bibitem[Xiong et~al.(2024)Xiong, Varadarajan, Wu, Xiang, Xiao, Zhu, Dai, Wang,
  Sun, Iandola, Krishnamoorthi, and Chandra]{xiong2023-efficientsam}
Yunyang Xiong, Bala Varadarajan, Lemeng Wu, Xiaoyu Xiang, Fanyi Xiao, Chenchen
  Zhu, Xiaoliang Dai, Dilin Wang, Fei Sun, Forrest Iandola, Raghuraman
  Krishnamoorthi, and Vikas Chandra.
\newblock {EfficientSAM: Leveraged Masked Image Pretraining for Efficient
  Segment Anything}.
\newblock In \emph{Proceedings of the IEEE/CVF Conference on Computer Vision
  and Pattern Recognition (CVPR)}, pages 16111--16121, 2024.

\bibitem[Xu et~al.(2026)Xu, Agrawal, Zouhar, Freitag, and Deutsch]{xu2025-when}
Wenda Xu, Sweta Agrawal, Vil{\'{e}}m Zouhar, Markus Freitag, and Daniel
  Deutsch.
\newblock {When LLMs Benchmark Themselves: Deconstructing Self-Bias in
  Automated Evaluation}.
\newblock In \emph{Proceedings of the 2026 Conference on Empirical Methods in
  Natural Language Processing (EMNLP)}, pages 14447--14462. Association for
  Computational Linguistics, 2026.

\bibitem[Zhang et~al.(2023)Zhang, Han, Qiao, Kim, Bae, Lee, and
  Hong]{zhang2023-mobilesam}
Chaoning Zhang, Dongshen Han, Yu Qiao, Jung~Uk Kim, Sung-Ho Bae, Seungkyu Lee,
  and Choong~Seon Hong.
\newblock {Faster Segment Anything: Towards Lightweight SAM for Mobile
  Applications}.
\newblock \emph{arXiv preprint arXiv:2306.14289}, 2023.

\bibitem[Zhao et~al.(2023)Zhao, Ding, An, Du, Yu, Li, Tang, and
  Wang]{zhao2023-fastsam}
Xu Zhao, Wenchao Ding, Yongqi An, Yinglong Du, Tao Yu, Min Li, Ming Tang, and
  Jinqiao Wang.
\newblock {Fast Segment Anything}.
\newblock \emph{arXiv preprint arXiv:2306.12156}, 2023.

\bibitem[Zimmermann et~al.(2023)Zimmermann, Szeto, Pasquero, and
  Ratle]{zimmermann2023-samacoco}
Eric Zimmermann, Justin Szeto, Jerome Pasquero, and Frederic Ratle.
\newblock {Benchmarking a Benchmark: How Reliable is MS-COCO?}
\newblock \emph{arXiv preprint arXiv:2311.02709}, 2023.

\bibitem[Zobel(1998)]{zobel1998-reliable}
Justin Zobel.
\newblock {How reliable are the results of large-scale information retrieval
  experiments?}
\newblock In \emph{Proceedings of the 21st Annual International ACM SIGIR
  Conference on Research and Development in Information Retrieval}, pages
  307--314. ACM, 1998.

\end{thebibliography}
}
\end{document}